\documentclass[10pt,twocolumn,letterpaper]{article}

\usepackage[pagenumbers]{paper} %

\usepackage{cuted}    %
\usepackage{dsfont}
\usepackage{currfile} %

\newcommand{\captitle}[1]{\textbf{#1.}\ }

\usepackage{microtype}

\renewcommand{\paragraph}[1]{\vspace{.5em}\noindent\textbf{#1.}}  

\usepackage{xspace}

\DeclareMathOperator*{\argmin}{arg\,min}

\usepackage{soul}
\setuldepth{foobar}
\usepackage{booktabs}
\usepackage{amsmath,amssymb}
\usepackage{algorithm,algorithmic} 
\usepackage{xcolor}
\newcommand{\methodname}{\emph{GeoFix}\xspace}  
\newcommand{\xr}{\mathbf{x}_0}   %
\newcommand{\xp}{\mathbf{x}_1}   %
\newcommand{\xt}{\mathbf{x}_t}
\definecolor{pendorange}{RGB}{230,120,0}
\makeatletter
\newcommand{\citeneeded}{\@ifnextchar\bgroup{\citeneeded@arg}{\textcolor{red}{[cite]}}}
\newcommand{\citeneeded@arg}[1]{\textcolor{red}{[cite: #1]}}
\makeatother

\newif\ifshowcomments \showcommentstrue
\ifdefined\SUBMISSION\showcommentsfalse\fi   %
\ifshowcomments
\newcommand{\tb}[1]{{\textcolor{magenta}{[TB: #1]}}}
\newcommand{\mz}[1]{{\color{blue}[MZ: #1]}}
\newcommand{\ap}[1]{{\textcolor{teal}{[AP: #1]}}}
\newcommand{\pa}[1]{{\textcolor{violet}{[PA: #1]}}}
\else

\newcommand{\tb}[1]{\ifhmode\unskip\fi}\newcommand{\mz}[1]{\ifhmode\unskip\fi}\newcommand{\ap}[1]{\ifhmode\unskip\fi}\newcommand{\pa}[1]{\ifhmode\unskip\fi}
\fi
\usepackage{refcount}
\makeatletter
\newcommand{\supp@toplabel}[1]{\protected@write\@auxout{}{\string\newlabel{top@#1}{{\thesection}{\thepage}{}{}{}}}}
\newcommand{\suppsectionlabels}{\let\supp@origlabel\label\renewcommand{\label}[1]{\supp@origlabel{##1}\supp@toplabel{##1}}}
\def\supp@one#1,#2\@nil{\@ifundefined{r@top@#1}{Appendix}{\hyperref[#1]{Appendix~\getrefnumber{top@#1}}}}
\newcommand{\supp}[1]{\edef\supp@all{\zap@space#1 \@empty}\expandafter\supp@one\supp@all,\@nil}

\newcommand{\supptoplabel}[1]{\supp@toplabel{#1}}  %
\makeatother
\newcommand{\nbf}[1]{\paragraph{#1}}  %

\newcommand{\bestnote}[1]{\textbf{Bold}: best, \underline{underlined}: second best#1.}
\usepackage{titletoc}

\definecolor{paperblue}{rgb}{0.21,0.49,0.74}
\usepackage[pagebackref,breaklinks,colorlinks,allcolors=paperblue]{hyperref}

\def\confName{}
\def\confYear{}

\title{GeoFix: Repairing Sparse-View 3DGS Renders with Multi-View Geometric Diffusion}

\author{Tanushree Banerjee \qquad Inbum Park \qquad Pranav Asthana \\ Abhinav Shrivastava \qquad Matthias Zwicker\\[4pt]
University of Maryland, College Park\\
{\tt\small tbanerje@umd.edu, zwicker@umd.edu}\\[4pt]
{\small Project page: \url{https://tanushreebanerjee.github.io/geofix/}}
}

\newif\ifshowmain \showmaintrue
\newif\ifshowsupp \showsupptrue

\usepackage{lastpage}
\begin{document}

\hypertarget{mainpaper}{}\pdfbookmark[0]{Main paper}{mainpaper}

\ifshowmain
\maketitle
 
\begin{strip}
\centering
\includegraphics[width=.98\linewidth]{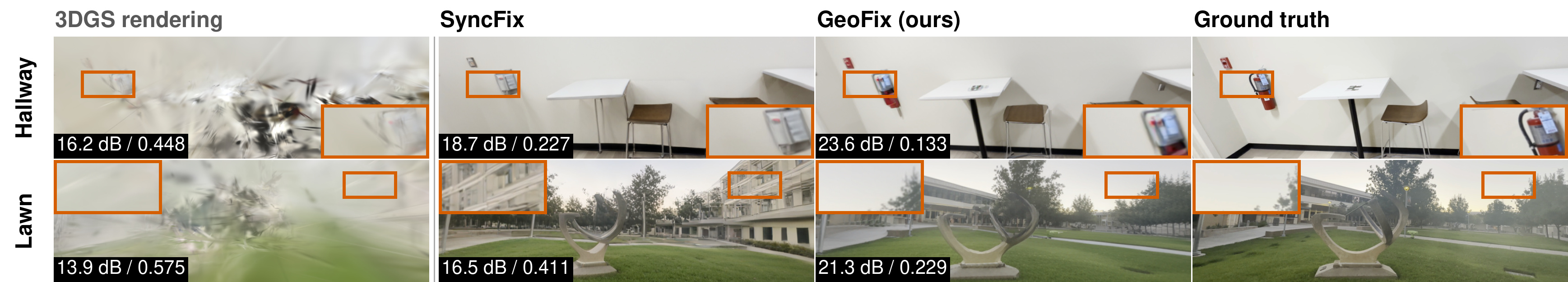}
\captionsetup{hypcap=false}
\captionof{figure}{
\captitle{\methodname{} repairs artifacts in sparse-view 3DGS renders using diffusion in a geometric foundation model latent space}
On severely degraded 3DGS renders (first column), prior work (second column)~\cite{li2026syncfix} retains artifacts or adds spurious content, such as generating a phone instead of a fire extinguisher in the hallway and hallucinating a building in the lawn (see insets). By conditioning on the nearest training views and a warp of all training views to the target render camera, \methodname{} (third column) repairs the render more accurately.}
\captionsetup{hypcap=true}
\label{fig:\currfilebase}
\end{strip}

\begin{abstract}
Sparse-view 3D Gaussian splatting (3DGS) renders often suffer from floaters, blur, and missing geometry. 
Diffusion models adapted to refine 3DGS renders can mitigate such artifacts. 
However, refiners built on single-view or video diffusion models lack explicit geometric supervision and can hallucinate content inconsistent with the training views.
We introduce \methodname, which instead refines renders in the latent space of a geometric foundation model trained on multi-view 3D reconstruction tasks. This provides a geometry-aware representation for relating the degraded render to the training views.
\methodname also warps all training views into the target camera and uses the resulting pixel-aligned image, together with the nearest training views, to guide refinement.
Our approach achieves state-of-the-art performance across a range of metrics and datasets, with the highest PSNR on the held-out DL3DV test set (20.44 vs.\ 18.13\,dB for the best prior method) and on six unseen datasets, with the largest gains on nuScenes (19.89 vs.\ 17.54\,dB) and RealEstate10K (23.36 vs.\ 21.17\,dB).
\end{abstract}

\section{Introduction}
\label{sec:intro}
While 3D Gaussian splatting (3DGS) fits well to its input training images, renders from novel camera poses often suffer from floaters, blur, and holes. Generative refiners restore such renders using diffusion models fine-tuned on pairs of degraded and clean images~\cite{wu2025difix3d, li2026syncfix}. 
Under severe degradations, however, refiners may generate plausible-looking content that is not present in the scene (\cref{fig:teaser}). 

In sparse settings, training views are typically far from each other and from the desired target camera poses, exacerbating degradation in 3DGS reconstructions and target-view renders. 
However, even training views far from the target camera may contain useful information about surfaces visible in the target view.
Prior generative refiners leverage this information by using a subset of training views as \emph{reference views} that a model conditions on along with the degraded render~\cite{wu2025difix3d, li2026syncfix}. 
However, these methods build on single-view or video diffusion models that do not explicitly model geometric correspondences between distant reference and target views.

We introduce \methodname, which combines two complementary ways of using the training views to repair degraded renders.
First, \methodname repairs the render in the multi-view feature space of a frozen geometric foundation model \cite{depthanything3, jang2026repurposing}, which jointly attends to all input views of the scene. 
We cast artifact removal as a latent bridge \cite{chadebec2025lbm} between the source distribution of multi-view features extracted from degraded renders and the target distribution of features extracted from their clean counterparts.
Second, \methodname reprojects the training views into the target camera using predicted depth maps. This provides pixel-aligned evidence from the observed scene, reducing the need for the model to infer correspondences through attention alone.
Thus, the resulting image, i.e., the \emph{warp}, is pixel-aligned with the target view.
If depth estimates are inaccurate, however, naive forward reprojection leads to artifacts.
We propose a warp construction that mitigates these issues.
On held-out test scenes from DL3DV, \methodname outperforms prior work across all image-quality, geometry and semantic metrics. 
We evaluate our method's zero-shot generalization ability on six unseen datasets, where we achieve the highest PSNR on all datasets and outperform prior work on most datasets. 
In summary, our contributions are as follows.
\begin{enumerate}
\item \textbf{A refiner for degraded 3DGS renders}, building on diffusion in the latent space of a geometric foundation model.

\item \textbf{A multi-view warping approach that provides pixel-aligned conditioning} from all training views, with visibility checks and reliability cues to reduce errors from inaccurate depth estimates.

\item \textbf{State-of-the-art results} across a broad set of test data including DL3DV, Mip-NeRF 360, Nerfbusters, Tanks and Temples, Deep Blending, RealEstate10K, and nuScenes.

\end{enumerate}

\section{Related Work}
\label{sec:related}
\paragraph{Generative repair of 3D reconstructions}
Several methods repair renders of sparse-view radiance fields \cite{mildenhall2020nerfrepresentingscenesneural} and 3DGS \cite{kerbl20233dgaussiansplattingrealtime} reconstructions with pretrained generative priors. 
Image-diffusion refiners map each render to a clean image in a single step, conditioned on a reference view, and distill the repaired views back into the 3D representation~\cite{wu2025difix3d}. Video and multi-view refiners repair a trajectory or a set of renders jointly to keep them consistent across views, often anchored on clean frames or reference views that are fed back into reconstruction or optimization ~\cite{liu20243dgsenhancerenhancingunbounded3d, yin2025gsfixerimproving3dgaussian, wu2025genfusionclosingloopreconstruction, vuong2026fixanything, wang2026artifactworldscaling3dgaussian}.
Latent bridge-based refiners transport several renders' latents jointly to clean latents in one step ~\cite{li2026syncfix}. 
A prior line of work \cite{zhou2023nerflixhighqualityneuralview, zhou2023nerflixnerflixgeneralnerfagnostic} restores NeRF renders by aggregating neighboring training views in a restoration network. 
Sparse-view 3DGS methods regularize the reconstruction itself \cite{zhu2024fsgsrealtimefewshotview, li2024dngaussianoptimizingsparseview3d, zhang2024corgssparseview3dgaussian, yang2024gaussianobjecthighquality3dobject}. Refiners, which act on its renders, are complementary.
Unlike these methods, which work in the latent space of a 2D image or video autoencoder and condition on a few clean training views, \methodname~works in the multi-view feature space of a geometric foundation model~\cite{depthanything3, jang2026repurposing} and re-projects all training views into the target camera via a warp.

\paragraph{Generative novel-view synthesis and foundation-model latents}
Multi-view diffusion models have been used to 
(i) synthesize novel views from one or more posed images~\cite{liu2023zero1to3, gao2024cat3d}, 
(ii) regularize sparse-view 3D reconstruction~\cite{wu2023reconfusion, gao2024cat3d}, 
(iii) synthesize views from sparse posed images with video, splatting or image-based rendering priors \cite{yu2024viewcraftertamingvideodiffusion, you2025nvssolvervideodiffusionmodel, chen2024mvsplat360feedforward360scene, chan2023genvs, sargent2024zeronvszeroshot360degreeview, suhail2022generalizablepatchbasedneuralrendering, t2023attentionnerfneeds}, and
(iv) condition the generator on the input images re-projected into the target view with monocular depth and a mask of observed pixels~\cite{celen2026genrec, seo2024genwarpsingleimagenovel}. 
Additionally, prior work \cite{kang2026geonvsgeometrygroundedvideo} grounds video-diffusion features in 3D Gaussians built from the posed references to generate novel views.
Geometric foundation models~\cite{depthanything3, wang2025vggtvisualgeometrygrounded} predict geometry and appearance from one or many images, with features describing all input views in one geometrically consistent latent space. These features have been used as the latent space of diffusion transformers for novel view synthesis~\cite{jang2026repurposing} and for completing the tokens of feed-forward 3D reconstructions~\cite{lee2026densitokmakingfeedforward3d}.
These methods generate the target view from noise, whereas \methodname~refines from an existing render.

\section{\methodname}
\label{sec:method}
\begin{figure*}[t]
  \centering
  \includegraphics[width=.92\textwidth]{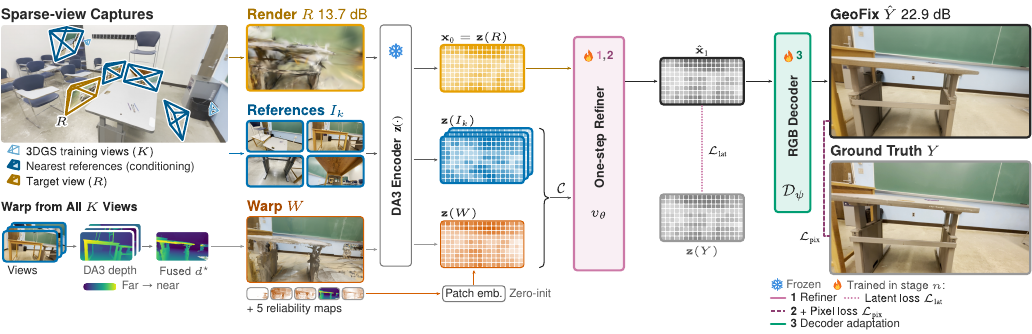}
  \caption{\captitle{Method overview} \methodname uses a frozen geometric foundation model $\mathbf z(\cdot)$ \cite{depthanything3} (\cref{sec:latent}) to encode three types of inputs: (i) the sparse-view 3DGS render $R$, (ii)  $M$ training view references $I_k$, and (iii) the warp $W$, a reprojection of all $K$ training views into the target camera, leveraging their predicted depths $d^*$.  We also enhance the warp with five \textit{reliability maps}, mapped by a learned patch embedding whose output is added to the warp's tokens. The latents of the references $I_k$ and the warp $W$ form the conditioning $\mathcal C$. Our one-step refiner $v_\theta$ maps the render latent $\xr=\mathbf z(R)$ to the clean target latent $\hat{\mathbf x}_1$. Finally, an adapted RGB decoder $\mathcal D_\psi$ returns the restored target view $\hat Y$. We train in three stages: (1) the refiner with a latent loss $\mathcal L_\text{lat}$ (\cref{sec:bridge}), (2) the refiner with an added pixel loss $\mathcal L_\text{pix}$ back-propagated through the frozen decoder, and (3) the decoder, adapted to the refiner's latents (\cref{sec:pixel}).} \label{fig:method}
\end{figure*}

\methodname uses a geometric foundation model as the latent space for multi-view diffusion, similar to recent techniques for novel view synthesis~\cite{jang2026repurposing,zheng2025diffusiontransformersrepresentationautoencoders}.
We extend this idea to \emph{refining} corrupted 3DGS renders. 
Given a degraded 3DGS render and its training images, \methodname~maps the render to a clean image as shown in~\cref{fig:method}. 
We design \methodname to combine the render, which is pixel-aligned but corrupted, and the training views, which are clean but misaligned, using two complementary ideas: 
first, we repair the render in the latent space of a frozen geometric foundation model (\cref{sec:latent}), which provides features that can relate content across different views.
Second, warping the training views (\cref{sec:warps}) brings observed content directly into the target camera, making those correspondences easier to use.
Where the warp has holes or errors, the refiner can still relate the render to the reference views in the shared latent space. Together, they reduce the need to hallucinate missing content.
\methodname then maps each render's latent to the clean latent in one step. 
Our method is trained with latent bridge matching  (\cref{sec:bridge}) in three stages (\cref{sec:pixel}).

\subsection{Preliminaries}
\label{sec:prelim}
\paragraph{Latent bridge matching}
Bridge matching \cite{chadebec2025lbm, albergo2025stochasticinterpolantsunifyingframework} learns a transport between two paired source and target distributions, rather than from noise to the target distribution as in standard flow matching \cite{lipman2023flowmatchinggenerativemodeling}.
Each training example is a pair of latents containing the source $\xr$ and target $\xp$ to which the source must be transformed. 
Time $t\in[0,1]$ indexes the path between them, and the state at $t$ is the stochastic interpolant
\begin{equation}
  \xt=(1-t)\,\xr+t\,\xp+\sigma\sqrt{t(1-t)}\;\boldsymbol\epsilon,\quad
  \boldsymbol\epsilon\sim\mathcal N(0,\mathbf I),
  \label{eq:bridge}
\end{equation}
which equals the source at $t=0$ and the target at $t=1$, with noise level $\sigma\ge0$.
A velocity network $v_\theta$ with parameters $\theta$ takes the state $\xt$, $t$ and a conditioning input $\mathcal C$. It is trained to predict the direction of the path, $\xp-\xr$, with the loss
\begin{equation}
  \mathcal L_\text{lat}=\mathbb E_{(\xr,\xp),\,t,\,\boldsymbol\epsilon}\,\big\|v_\theta(\xt,t,\mathcal C)-(\xp-\xr)\big\|_2^2.
  \label{eq:latloss}
\end{equation}
In \methodname, $\xr$ is the latent of the 3DGS render of a target view and $\xp$ the latent of its ground-truth image (\cref{sec:bridge}). We use latent bridge matching as our training objective. Training samples the time $t$ along the path while at inference the refiner is evaluated once at $t{=}0$, so a render is refined in one step (\cref{sec:bridge}).

\paragraph{Geometric latent diffusion}
Geometric latent diffusion (GLD) \cite{jang2026repurposing} encodes every view of a scene with a frozen Depth Anything~3 (DA3) encoder \cite{depthanything3}, which attends over all tokens from different views and puts them in one geometrically consistent latent space.
A multi-view diffusion transformer (DiT) \cite{Peebles2022DiT} jointly denoises the latents of the target views in this latent space.
Finally, a decoder maps the denoised latents back to pixels.
The refiner must learn the correspondence between the render and the training views where they see the same surface. 
Since DA3's features already place such corresponding content in one geometry-aware latent space, the correspondence does not have to be learned from scratch, making DA3 latent space well-suited for the task of artifact removal and refinement of sparse-view 3D reconstruction.

\subsection{Problem Setup}
\label{sec:setup_problem}
A scene is observed by $K$ clean training images $\{I_k\}_{k=1}^{K}$ at known camera poses, and a 3DGS reconstruction is fit to these training images.
The trained 3DGS model renders $R$ at a held-out target camera, %
and we denote the target's corresponding ground-truth image as $Y$. %
\methodname estimates
\begin{equation}
  \hat Y=\text{\methodname}\big(R,\,W,\,\{I_k\}_{k\in\mathcal S}\big),
  \label{eq:setup}
\end{equation}
from the target's render $R$, its warp $W$ (\cref{sec:warps}), and a subset of $M$ training views that serve as references, indexed by $\mathcal S=\{s_1,\dots,s_M\}\subseteq\{1,\dots,K\}$.
\methodname can refine several targets in one forward pass, each with its own render and warp and all sharing the references. 
We evaluate \methodname with up to four targets per forward pass but describe the method for a single target for simplicity. 

In the following sections, we describe how \methodname~chooses the references and warps the training views to the target cameras (\cref{sec:warps}), encodes its inputs (\cref{sec:latent}), and maps the degraded renders to clean images with a learned bridge (\cref{sec:bridge}).

\subsection{Warping Training Views to the Target Camera}
\label{sec:warps}
\label{sec:slots}

Many surfaces that the target camera sees are observed by some training view.
To use these observations directly, we re-project the training views into the target camera leveraging their predicted depth, producing a \emph{warp}: an image whose pixels, and therefore whose latent tokens, are aligned with the target's.
The warp makes the correspondence between training and target pixels explicit. Without it, the refiner must find, for every target token, the reference tokens that show the same surface through attention alone.

\paragraph{References}
The refiner attends to a set $\mathcal S$ of $M$ reference views $\mathcal S=\{s_1,\dots,s_M\}$ directly (\cref{sec:setup_problem}), which supply appearance where the warp has holes or errors. We select the $M$ training views closest to the target as references, ranked by camera position and viewing direction, since nearby cameras are more likely to see the surfaces visible in the target from similar viewing angles. When a forward pass refines several targets, they share one set of $M$ references, to which the targets in turn add their nearest unused training view.

\paragraph{Warps}
The warp follows classical image-based rendering techniques.
We obtain the warp $W$ at target camera $\pi$ by re-projecting all $K$ training images into the target (not just the $M$ references) in four steps (\cref{fig:warp_construction}):

(i) DA3 \cite{depthanything3}, run once on all $K$ posed training images, predicts the depth map $D_k$ of every training view, with one shared scale optimized to best align the color of the training views upon re-projection.

(ii) Each view proposes a candidate depth $d_k(\mathbf p)$ for every target pixel $\mathbf p$ by z-buffered forward projection.

(iii) The \emph{empty-space test} counts, for each candidate depth $d_k(\mathbf p)$, the views $V_k(\mathbf p)$ that see through its 3D point. The target depth $d^\star(\mathbf p)$ is the nearest candidate that no view sees through.

(iv) The \emph{visibility test} keeps the set $\mathcal V(\mathbf p)$ of training views that see the surface point $\mathbf X^\star(\mathbf p)$ at depth $d^\star(\mathbf p)$, with a depth tolerance that widens on steep surfaces (\supp{sec:supp_method_warp}).
With $\mathbf X_k=\mathbf X(\mathbf p,d_k(\mathbf p))$ the 3D point of candidate $k$, $\mathbf X^\star=\mathbf X(\mathbf p,d^\star(\mathbf p))$, $\mathbf u_k=\Pi_k\mathbf X^\star$ its pixel in view $k$ and $\operatorname{depth}_q(\cdot)$ a point's depth in camera $q$,
\begin{equation}
  \begin{aligned}
    V_k(\mathbf p)&=\textstyle\sum_{q\neq k}\mathds 1\big[D_q(\Pi_q\mathbf X_k)>(1+\tau)\operatorname{depth}_q(\mathbf X_k)\big],\\
    d^\star(\mathbf p)&=\min\{d_k(\mathbf p)\mid V_k(\mathbf p)=0\},\\
    \mathcal V(\mathbf p)&=\{k\mid D_k(\mathbf u_k)\ge(1-\beta-\kappa\gamma_k)\operatorname{depth}_k(\mathbf X^\star)\},
  \end{aligned}
  \label{eq:tests}
\end{equation}
where $\mathds 1[\cdot]$ is 1 if its condition holds and 0 otherwise, and $\gamma_k$ is view $k$'s relative depth slope.
Before the visibility test, $d^\star$ is smoothed with a $7{\times}7$ median filter, which replaces each depth by the median depth in its $7{\times}7$ neighborhood. The empty-space test, the slope-aware visibility test and the median filter each make the warp more accurate. 
We further explain the constants ($\tau{=}0.08$, $\beta{=}0.2$, $\kappa{=}8$), the depth scale fit and the derivation of the two tests in \supp{sec:supp_method_warp}.

\paragraph{Blending the visible views}
The warp's final color at $\mathbf p$ is a weighted average of the colors that the visible views $\mathcal V(\mathbf p)$ see at the surface point, sampled by backward warping. The weights are predicted per pixel by a small network, the \emph{chooser} $g_\phi$, from \emph{reliability cues} $\mathbf a_k(\mathbf p)$ that describe how much training view $k$ can be trusted at $\mathbf p$: whether it passes the visibility test, how close its camera is to the target's, how well its own depth agrees with the surface point, its stretch and its color deviation.
The \emph{stretch} is the number of target pixels that one pixel of view $k$ covers after re-projection: a strongly stretched view is magnified, so its colors are blurred.
The \emph{color deviation} is how far view $k$'s color is from those of the other visible views: an outlier is likely occluded or misaligned. In summary, the final color $W(\mathbf p)$ is
\begin{equation}
  \begin{aligned}
    W(\mathbf p)&=\sum_{k\in\mathcal V(\mathbf p)} \omega_k(\mathbf p)\, I_k(\mathbf u_k),\\
    \boldsymbol\omega(\mathbf p)&=\operatorname{softmax}_{k\in\mathcal V(\mathbf p)}\, g_\phi\big(\mathbf a_k(\mathbf p)\big),
  \end{aligned}
  \label{eq:warp}
\end{equation}
where $I_k(\mathbf u_k)$ is training image $k$'s color at $\mathbf u_k$ and $\omega_k(\mathbf p)$ its weight.
From the same quantities, we also compute five per-pixel \emph{reliability maps}, which are given to $v_\theta$ with the warp (\cref{sec:bridge}, \supp{sec:supp_warp}).

\paragraph{Warp holes and conditioning}
Holes in the warp, i.e. regions of the target that no training view sees, are filled via push-pull interpolation \cite{Grossman1998PointSR}. 
The reference and warp latents form the conditioning $\mathcal C=\{\mathbf z(I_k)\}_{k\in\mathcal S}\cup\{\mathbf z(W)\}$, with the encoder $\mathbf z(\cdot)$ of \cref{sec:latent}.

\begin{table*}[t]
  \centering\footnotesize
  \caption{\textbf{DL3DV test set results.} Refs.: reference views per forward pass. $^\star$: the same 4 or 8 training views shared by all targets of a forward pass chosen via our method (\cref{sec:setup}). 1/view: each target's nearest training view, as in SyncFix. $^\ddagger$: consecutive targets refined in the same forward pass (in) and pairs that occur over two forward passes (across). 
  \bestnote{ (in all tables)}}
  \resizebox{\textwidth}{!}{
\setlength{\tabcolsep}{2.4pt}
\begin{tabular}{llccccccccccccc}
\toprule
& & \multicolumn{5}{c}{Image quality} & \multicolumn{2}{c}{PSNR$\uparrow$ by region} & \multicolumn{4}{c}{Geometry and semantics} & \multicolumn{2}{c}{Consistency$^\ddagger$ (in / across)} \\
\cmidrule(lr){3-7}\cmidrule(lr){8-9}\cmidrule(lr){10-13}\cmidrule(lr){14-15}
Method & Refs. & PSNR$\uparrow$ & SSIM$\uparrow$ & LPIPS$\downarrow$ & DSim$\downarrow$ & FID$\downarrow$ & obs. & unobs. & AbsRel$\downarrow$ & $\delta_1\uparrow$ & mIoU$\uparrow$ & mIoU$_\text{unobs}\uparrow$ & CVSC$\uparrow$ & Reproj.\,(px)$\downarrow$ \\
\midrule
3DGS render (input) & -- & 16.53 & .61 & .46 & .31 & 83.33 & 16.77 & 14.75 & .23 & .68 & .73 & .62 & .83\,/\,.83 & 5.20\,/\,5.16 \\
\midrule
Difix3D+ & 1 & 16.76 & .58 & .34 & .15 & 12.94 & 17.02 & 15.05 & .18 & .77 & .72 & .62 & .83\,/\,.83 & 11.47\,/\,11.20 \\
GenRec & 2 & 15.02 & .50 & .48 & .17 & 12.94 & 15.23 & 14.54 & .20 & .76 & .60 & .57 & .84\,/\,.79 & 13.12\,/\,22.96 \\
GLD (released; no render) & 4$^\star$ & 16.89 & .54 & .42 & .15 & 16.22 & 17.22 & 15.63 & .18 & .76 & .67 & .62 & .84\,/\,.82 & 11.21\,/\,14.76 \\
\midrule
SyncFix (paper ckpt.) & 1/view & 18.02 & .58 & \underline{.29} & .12 & 12.09 & 18.27 & 16.83 & .13 & .83 & \underline{.74} & \underline{.67} & \underline{.85}\,/\,.83 & 7.19\,/\,8.09 \\
SyncFix (official ckpt.) & 1/view & 18.13 & \underline{.59} & .30 & .12 & 12.83 & 18.35 & 17.34 & \underline{.12} & \underline{.85} & \underline{.74} & \underline{.67} & \textbf{.86}\,/\,.83 & \textbf{4.79}\,/\,\underline{5.70} \\
SyncFix (paper ckpt.) & 4$^\star$ & 18.06 & .58 & \underline{.29} & \underline{.11} & 11.51 & 18.32 & 16.85 & .13 & .84 & \underline{.74} & \underline{.67} & \underline{.85}\,/\,\underline{.84} & 7.55\,/\,7.86 \\
SyncFix (paper ckpt.) & 8$^\star$ & 18.03 & .58 & \underline{.29} & \underline{.11} & 11.92 & 18.28 & 16.82 & .13 & .84 & \underline{.74} & \underline{.67} & \underline{.85}\,/\,\underline{.84} & 7.54\,/\,7.52 \\
\midrule
\methodname & 4$^\star$ & \underline{20.34} & \textbf{.67} & \textbf{.26} & \textbf{.09} & \underline{9.66} & \underline{20.80} & \underline{18.55} & \textbf{.10} & \textbf{.88} & \textbf{.80} & \textbf{.73} & \underline{.85}\,/\,\textbf{.85} & 5.80\,/\,5.72 \\
\methodname\ (final) & 8$^\star$ & \textbf{20.44} & \textbf{.67} & \textbf{.26} & \textbf{.09} & \textbf{9.56} & \textbf{20.91} & \textbf{18.67} & \textbf{.10} & \textbf{.88} & \textbf{.80} & \textbf{.73} & \underline{.85}\,/\,\textbf{.85} & \underline{5.79}\,/\,\textbf{5.23} \\
\bottomrule
\end{tabular}
}  
  \label{tab:main}
\end{table*}

\subsection{Encoding and Decoding in Geometric Latent Space}
\label{sec:latent}

The render, the references, and the warp $W$ (\cref{sec:warps}) are encoded together in one pass over all views by the frozen DA3 encoder~\cite{depthanything3}.
We build on GLD (\cref{sec:prelim}), a cascaded diffusion model over DA3 features whose first level is the feature map of a single DA3 block.
Following recent work improving upon representation autoencoders~\cite{singh2026raev2}, we replace this single block with a \emph{summed latent} $\mathbf z(\cdot)$, the normalized average of DA3 blocks 4 to 7,
\begin{equation}
  \mathbf z(I)=\Big(\tfrac{1}{|\Lambda|}\sum_{l\in\Lambda} \mathbf f^{l}(I)-\boldsymbol\mu\Big)\oslash\mathbf s,
  \qquad \Lambda=\{4,5,6,7\},
  \label{eq:latent}
\end{equation}
where $\mathbf f^l(I)$ are the tokens of image $I$ at block $l$, $(\boldsymbol\mu,\mathbf s)$ are per-channel statistics over the training set, and $\oslash$ is element-wise division.
A direct decoder $\mathcal D_\psi$, initialized from GLD's RGB decoder, maps the summed latent to pixels, which also removes the cascade's second diffusion stage at inference.

\Cref{sec:bridge} describes our refiner $v_\theta$ in this latent space.

\begin{figure*}[t]
  \centering
  \includegraphics[width=.92\textwidth]{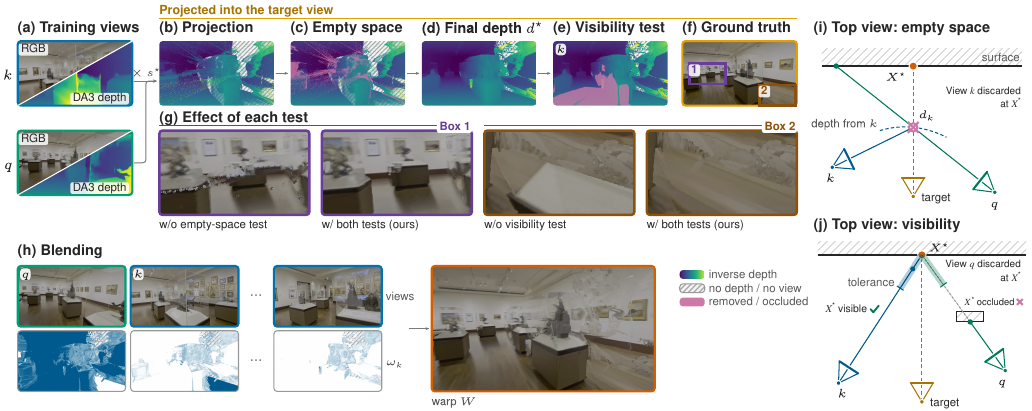}

  \caption{\textbf{Warping training views to the target camera}.
  For every target pixel, the warp $W$ collects the colors of the training views that see the same surface point. It is built in four steps, shown here for two training views (a) and one test target, visualized in the target camera.
  (b)~each training view's DA3 depth map is projected into the target, so each target pixel gets one depth \emph{candidate} per view,
  (c)~empty-space test: candidates that another view sees through are removed,
  (d)~the nearest remaining candidate gives the surface depth $d^\star$ and the surface point $\mathbf X^\star$,
  (e)~visibility test: a training view is kept only if it sees $\mathbf X^\star$ (pink: pixels where $\mathbf X^\star$ is occluded from view $k$).
  (h)~The colors of the views that pass are blended with per-view weights $\omega_k$ (bottom row) into $W$.
  (f)~The target's ground-truth image.
  (g)~The warp inside boxes 1 and 2 of (f), without each test and with both. Without the empty-space test, wrong candidates leave floating fragments (box~1). Without the visibility test, views that cannot see the floor paint the pedestal onto it (box~2).
  (i,\,j)~Top views of the two tests. In (i), $q$ sees through $k$'s candidate $d_k$, which is removed. 
  In (j), $\mathbf X^\star$ is visible from $k$ and occluded from $q$, whose color is discarded.}
  \label{fig:warp_construction}
\end{figure*}

\subsection{Latent Bridge Refiner}

\label{sec:bridge}
\paragraph{Architecture} The refiner $v_\theta$ is GLD's multi-view diffusion transformer, initialized from GLD's weights.
Its input is a sequence of \emph{slots}, each holding the latent tokens of one image: one slot for each of the $M$ references, one for the warp and one for the target. Every layer applies self-attention over the tokens of all slots together, so reference and warp tokens are used in the same way: as additional views of the scene. Note that the warp is not concatenated channel-wise with the render, and the references use no separate cross-attention. At inference, only the target slot's output is decoded.
Every slot is given the camera pose of its image in the same two ways -- the camera's Pl\"ucker ray map and a flag channel marking the slot as reference, warp or target -- which are mapped by a patch embedding whose output is added to the slot's tokens. Attention uses a relative camera encoding~\cite{li2025cameras}. Since the warp is an image at the target camera, the warp's slot is given the target's camera. The five reliability maps are mapped by a second, zero-initialized patch embedding, whose output is also added to the warp slot's tokens.

\paragraph{Training}
For a target, let $\xr=\mathbf z(R)$ be the latent of its render, the bridge's source, and $\xp=\mathbf z(Y)$ the latent
of its ground-truth image, the bridge's target.
We train $v_\theta$ to transport $\xr$ to $\xp$ with the bridge of \cref{eq:bridge}, a small $\sigma$ and \cref{eq:latloss}, drawing the time $t$ uniformly from four training time steps, $t\in\{0,\tfrac14,\tfrac12,\tfrac34\}$.
The references and the warp are used only as conditioning slots, and the render only as the bridge's starting point, i.e. the initial state of the target's slot. 

\paragraph{One-step refinement}
As the regression target $\xp-\xr$ is constant along the path, the network's output at $t=0$ estimates the full displacement, i.e. its conditional mean given the render and the evidence. 
At inference, our refiner is a one-step residual predictor from the render. With $\sigma{=}0.005$ and a target independent of $t$ (\cref{eq:bridge}), it is evaluated once at $t{=}0$, without sampling:
\begin{equation}
  \hat{\mathbf x}_1=\xr+v_\theta(\xr,0,\mathcal C),\quad \hat Y=\mathcal D_\psi(\hat{\mathbf x}_1).
  \label{eq:onestep}
\end{equation}

\subsection{Pixel-Space Training}
\label{sec:pixel}
\paragraph{Pixel stage}
With the latent $L_2$ loss alone, decoded images are accurate on average but blurry. 
After training with $\mathcal L_\text{lat}$, we fine-tune all of $v_\theta$ with a loss on decoded images, back-propagated through the frozen decoder. 
With the decoded one-step estimate $\hat Y_t=\mathcal D_\psi\big(\xt+(1-t)\,v_\theta(\xt,t,\mathcal C)\big)$ and the target's ground-truth image $Y$, 
\begin{equation}
  \begin{aligned}
    \mathcal L={}&\mathcal L_\text{lat}+\lambda_\text{lp}\,\mathrm{LPIPS}(\hat Y_t,Y)\\
    &+\|\hat Y_t-Y\|_1+1-\mathrm{SSIM}(\hat Y_t,Y),
  \end{aligned}
  \label{eq:pixloss}
\end{equation}
at any of the four training time steps along $t$ (\cref{sec:bridge}). 

\paragraph{Decoder adaptation}
After refiner training in the previous two stages, its latents may still be slightly off-distribution from the latents the pretrained RGB decoder was trained on. 
To adapt the decoder to our refiner's latents, we freeze $\theta$ and finetune the decoder on the training targets $\hat{\mathbf x}_1$ with reconstruction and adversarial losses (\supp{eq:decft}).

\section{Experiments}
\label{sec:experiments}
\begin{figure*}[t]
  \centering
  \includegraphics[width=.98\textwidth]{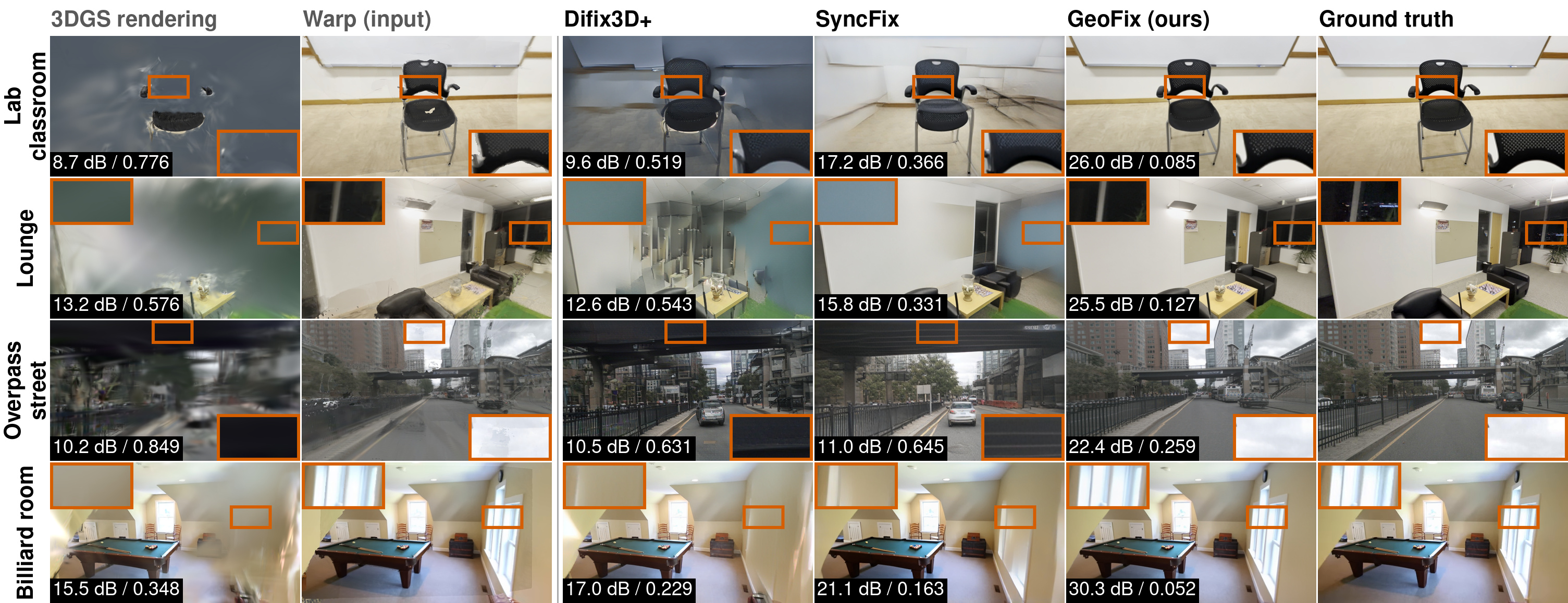}

  \caption{\textbf{Qualitative comparison.} The top two rows are from our DL3DV \cite{Ling_2024_CVPR} test split and the bottom two are from datasets unseen in training, nuScenes and RealEstate10K.
  Where the render contains almost nothing (top row), Difix3D+ and SyncFix invent a distorted chair. \methodname{} (8 references) rebuilds it from the warp.
  Content missing from the render but seen by training views, such as the night window in the second row, is recovered by \methodname{} and painted over by the baselines.
  When the render is destroyed (third row), both baselines reproduce their reference views, which show the overpass from another position. 
  \methodname's warp accurately maps the true scene to the target camera, where the sky is open. In the fourth row, the baselines paint the window over with wall, while our method recovers the window accurately.}
  \label{fig:qual}
\end{figure*}

\subsection{Experimental Setup}
\label{sec:setup}

\paragraph{Data}
We train and test our model on the DL3DV \cite{Ling_2024_CVPR} data prepared by prior work \cite{li2026syncfix}, obtained by fitting 3DGS models to $K\in\{6,8,10,12\}$ training views for 1k and 3k training iterations.
The train split consists of 544{,}300 pairs of 3DGS renders and their respective ground-truth DL3DV frames of 642 scenes.  %
The test split has 41{,}078 views of 40 other DL3DV scenes (\cref{tab:main}).
As in SyncFix~\cite{li2026syncfix}, the test targets of a scene are grouped into runs of up to five consecutive test views, \ie neighboring frames along the camera path.

\paragraph{Baselines}
We compare with (i) \textit{Difix3D+} \cite{wu2025difix3d}, which refines each view with a reference image, 
(ii) \textit{SyncFix} \cite{li2026syncfix}, which refines several views jointly (two released checkpoints, and with our 8 references),
(iii) \textit{GenRec}~\cite{celen2026genrec}, which conditions a video model on forward-projected warps, and
(iv) \textit{GLD}~\cite{jang2026repurposing}, a novel view synthesis model in DA3 latent space that synthesizes the target from the references without a 3DGS render. GLD runs at its training resolution, $504{\times}280$, and its outputs are resized to $960{\times}540$ for scoring, like every other method's.
We do not evaluate the video model FixAnything~\cite{vuong2026fixanything} in \cref{tab:main} since the test data we use for evaluation from prior work \cite{li2026syncfix} does not satisfy the constraints of a video model, which expects reference and target views to lie along a smooth camera trajectory. Moreover, since FixAnything~\cite{vuong2026fixanything} does not publish an evaluation protocol for the zero-shot datasets, we do not include a comparison to it in \cref{tab:zeroshot}. Instead, we evaluate the video model FixAnything~\cite{vuong2026fixanything} on its own benchmark (\cref{tab:fa_bench}).
We train none of the baselines: each is run with its released weights. Difix3D+ refines one target from its nearest training view, while SyncFix refines 5 targets in one pass, each with its nearest training view.
\methodname~refines up to 4 targets per forward pass with $M{=}4$ or 8 references shared by all of them. The targets take turns picking their nearest unused training view as references.

\begin{table*}[t]
  \centering\footnotesize
  \caption{\textbf{Zero-shot generalization} on datasets not seen in training by SyncFix and \methodname. Every method is scored on the same views at $960{\times}540$. Difix3D+ and SyncFix get each target's nearest training view, as in their papers. SyncFix refines 5 targets with their 5 references jointly. \methodname shares 8 references for the up to 4 targets in a single forward pass. 
  }
  \resizebox{\textwidth}{!}{
\setlength{\tabcolsep}{2.2pt}
\begin{tabular}{l|ccc|ccc|ccc|ccc|ccc|ccc}
\toprule
 & \multicolumn{3}{c|}{Mip-NeRF\,360} & \multicolumn{3}{c|}{Nerfbusters} & \multicolumn{3}{c|}{Tanks\,\&\,Temples} & \multicolumn{3}{c|}{Deep Blending} & \multicolumn{3}{c|}{RealEstate10K} & \multicolumn{3}{c}{nuScenes} \\ %
Method & PSNR$\uparrow$ & SSIM$\uparrow$ & LPIPS$\downarrow$ & PSNR$\uparrow$ & SSIM$\uparrow$ & LPIPS$\downarrow$ & PSNR$\uparrow$ & SSIM$\uparrow$ & LPIPS$\downarrow$ & PSNR$\uparrow$ & SSIM$\uparrow$ & LPIPS$\downarrow$ & PSNR$\uparrow$ & SSIM$\uparrow$ & LPIPS$\downarrow$ & PSNR$\uparrow$ & SSIM$\uparrow$ & LPIPS$\downarrow$ \\
\midrule
3DGS render & 17.06 & .527 & .459 & 14.49 & .535 & .606 & 13.11 & .478 & .581 & 17.24 & .650 & .482 & 20.23 & .786 & .266 & 15.63 & .577 & .625 \\
\midrule
Difix3D+ & 16.91 & \underline{.475} & .364 & 14.63 & .492 & .503 & 13.47 & .448 & .438 & 16.97 & .599 & .411 & 21.05 & \underline{.790} & .188 & 16.24 & .514 & .428 \\
SyncFix & \underline{16.96} & .425 & \textbf{.339} & \underline{15.52} & \underline{.503} & \textbf{.458} & \underline{14.67} & \underline{.468} & \underline{.387} & \underline{17.03} & \underline{.603} & \underline{.367} & \underline{21.17} & .759 & \underline{.184} & \underline{17.54} & \underline{.550} & \underline{.400} \\
\methodname & \textbf{18.07} & \textbf{.499} & \underline{.349} & \textbf{16.64} & \textbf{.550} & \underline{.465} & \textbf{15.93} & \textbf{.526} & \textbf{.372} & \textbf{18.34} & \textbf{.650} & \textbf{.340} & \textbf{23.36} & \textbf{.836} & \textbf{.153} & \textbf{19.89} & \textbf{.618} & \textbf{.349} \\
\bottomrule
\end{tabular}
}
  \label{tab:zeroshot}
\end{table*}

\paragraph{Metrics}
\textit{Image quality}: PSNR, SSIM, LPIPS ~\cite{zhang2018unreasonableeffectivenessdeepfeatures} (AlexNet), DreamSim ~\cite{fu2023dreamsim} (DSim), and FID~\cite{heusel2018ganstrainedtimescaleupdate}, all against the ground-truth image at $960{\times}540$ resolution. \textit{PSNR by region}: PSNR over the pixels that at least one training view sees (obs.) and over those no training view sees (unobs.), each averaged over the views where the region covers at least 1\% of the frame. 
\textit{Geometry}: we predict depth from the output and from the ground-truth image with MoGe-2~\cite{wang2025moge2accuratemonoculargeometry} and compare the two, after per-image median scaling, with the standard depth metrics Absolute Relative error (AbsRel) and $\delta_1$~\cite{eigen2014depthmappredictionsingle}. 
\textit{Semantics}: SAM~2~\cite{ravi2024sam2segmentimages} segments the ground-truth image automatically, and each mask's box and point then prompt SAM~2 identically on the output and on the ground truth. We report the mean IoU of the two masks, over the whole image (mIoU) and over unobserved pixels only (mIoU$_\text{unobs}$). 
\textit{Cross-view consistency}, between consecutive target views: CVSC~\cite{li2026syncfix}, the similarity of DINOv3 features at matched keypoints, which measures how much two outputs agree, not whether they are correct, and the reprojection error (Reproj.). For every keypoint match between the two outputs, Reproj. measures the distance in pixels of each keypoint from the epipolar line of its match under the ground-truth cameras~\cite{Hartley2004}, averaged over both directions, and takes the median over matches.
Both metrics are reported in two settings: \emph{in pass} aggregates over pairs refined in a single forward pass, while \emph{across} aggregates over pairs from two consecutive passes. A refiner sees a few target views per pass, so a scene is refined in many passes, and the across-pass metrics show consistency over a whole scene, as needed to refit 3DGS or render a video.

\subsection{Results}
\label{sec:results}
\paragraph{Image reconstruction quality}
\label{sec:main}
On the DL3DV test set, \methodname~improves reconstruction quality over every baseline (\cref{tab:main}), on both image fidelity (PSNR, SSIM) and perceptual and distributional quality (DreamSim, FID). It is best on every image-quality, region, geometry and semantic metric, and only SyncFix's official checkpoint is more consistent within a forward pass.
With the same 8 references, it reaches 20.44\,dB PSNR, against 18.03\,dB for SyncFix and 16.53\,dB for the input renders.
Our inputs do not close the gap for SyncFix: given our references, it scores as with its own (\cref{tab:main}).
On FixAnything's test data, with all $K$ training views clean for both methods, \methodname{} is better on every metric at every $K$ (\cref{tab:fa_bench}).
\Cref{fig:qual} shows examples.

\begin{table}[t]
  \centering\footnotesize
  \caption{\textbf{FixAnything's DL3DV benchmark} on the 20 scenes of the 3DGS-Enhancer \cite{liu20243dgsenhancerenhancingunbounded3d} test split. Each method refines 3DGS renders trained for 7k iterations, following FixAnything's evaluation~\cite{vuong2026fixanything}.}
  \resizebox{\columnwidth}{!}{\setlength{\tabcolsep}{2.2pt}
\begin{tabular}{lccccccccc}
\toprule
 & \multicolumn{3}{c}{$K=3$} & \multicolumn{3}{c}{$K=6$} & \multicolumn{3}{c}{$K=9$} \\
\cmidrule(lr){2-4}\cmidrule(lr){5-7}\cmidrule(lr){8-10}
Method & PSNR & SSIM & LPIPS & PSNR & SSIM & LPIPS & PSNR & SSIM & LPIPS \\
\midrule
3DGS render & 13.03 & .368 & .551 & 14.65 & .429 & .453 & 16.54 & .511 & .373 \\
FixAnything & 14.62 & .441 & .431 & 17.67 & .552 & .292 & 19.50 & .616 & .238 \\
\methodname & \textbf{16.03} & \textbf{.483} & \textbf{.384} & \textbf{18.90} & \textbf{.587} & \textbf{.269} & \textbf{20.52} & \textbf{.647} & \textbf{.222} \\
\bottomrule
\end{tabular}
}
  \label{tab:fa_bench}
\end{table}

\begin{figure*}[t]
  \centering
   \includegraphics[width=.98\textwidth]{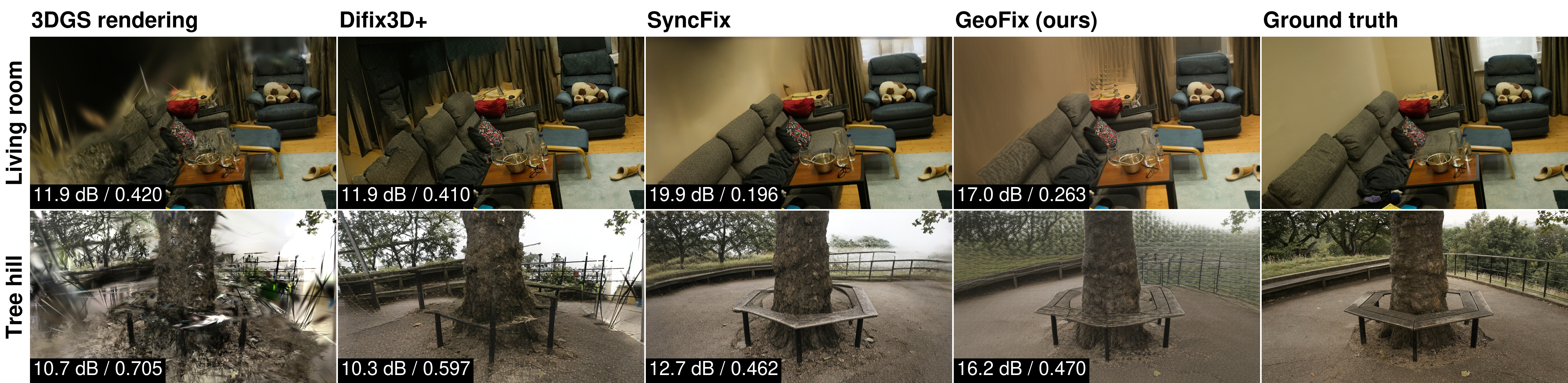}
  \caption{\textbf{Zero-shot failure cases.} 
  Top, Mip-NeRF\,360: \methodname~paints inaccurate waffle-like texture onto the wall, where SyncFix correctly paints a smooth wall. 
  Bottom, Mip-NeRF\,360: \methodname{} beats SyncFix in PSNR but generates inaccurate texture for the foliage.}
  \label{fig:zs_failure}
\end{figure*}

\paragraph{Geometry and consistency}
\label{sec:beyond}
\methodname also exhibits more accurate geometry and semantics than SyncFix, measured with an independent depth estimator \cite{wang2025moge2accuratemonoculargeometry} and segmenter \cite{ravi2024sam2segmentimages} (AbsRel .10 vs.\ .12, mIoU .80 vs.\ .74, \cref{tab:main}).
\Cref{fig:qual} illustrates this. When the render is nearly empty or destroyed, the baselines rebuild the scene from their reference image and place structures where that reference saw them (e.g. a distorted chair in the first row, and the overpass seen from another position in the third). The warp instead gives \methodname{} the scene as viewed from the target camera, so the chair, the window and the open sky are placed correctly where the ground truth has them.
Our method's cross-view consistency is on par within a forward pass and the best across passes. SyncFix synchronizes only the views it refines jointly, so its CVSC drops to about the input render's level across passes. On the other hand, \methodname~conditions every view on the same references and warps and maintains the same CVSC in both settings. Since CVSC only measures agreement, we also report the reprojection error, which across forward passes is 5.23\,px for \methodname~against 5.70 to 8.09\,px for SyncFix's checkpoints (\cref{tab:main}). As CVSC compares pairs of test views, not consecutive frames, it does not measure flicker. On the camera paths of our supplementary videos, \methodname~has the lowest flicker of all methods.

\paragraph{Zero-shot generalization}
\label{sec:zeroshot}
We evaluate \methodname~without fine-tuning on six datasets not seen in our training: Mip-NeRF\,360~\cite{barron2022mipnerf360unboundedantialiased}, Nerfbusters~\cite{warburg2023nerfbustersremovingghostlyartifacts}, Tanks and Temples~\cite{Knapitsch2017}, Deep Blending~\cite{deepblending}, RealEstate10K~\cite{re10kZhou2018} and nuScenes~\cite{caesar2020nuscenesmultimodaldatasetautonomous}, with sparse-view 3DGS renders built using the data creation pipeline of the SyncFix test set \cite{li2026syncfix}.
\methodname~has the highest PSNR on all six (\cref{tab:zeroshot}), with the largest margins on nuScenes and RealEstate10K. On Mip-NeRF\,360 and Nerfbusters, however, our approach trades perceptual quality for fidelity: SyncFix achieves better perceptual scores on these datasets, while \methodname~fills regions that no training view saw with flat, blurred surfaces (\cref{fig:zs_failure}). On all other zero-shot datasets, our approach beats baselines across all image quality metrics evaluated.

\subsection{Ablations}
\label{sec:ablations}

\paragraph{Iterative improvements from GLD to \methodname}
\Cref{tab:ladder} adds one change at a time to the released GLD checkpoint, which synthesizes the target from the references alone.
Giving GLD the render as an extra condition raises PSNR from 17.17 to 18.85\,dB.
Starting the bridge from the render and refining in one step brings it to 20.04\,dB.
The one-step prediction is accurate but blurry (DreamSim rises from .112 to .153). Our pixel loss training stage restores perceptual quality (.107).
Training at full resolution further raises PSNR from 19.32 to 20.00\,dB. Decoder adaptation mainly improves LPIPS and DreamSim. Using the summed latent rather than a single DA3 layer further improves PSNR. Additionally conditioning on the warp raises PSNR from 20.12 to 20.34\,dB. Finally, conditioning on 8 reference views rather than 4 gives an additional PSNR boost of 0.1\,dB.

\begin{table}[t]
  \centering\footnotesize
  \caption{\textbf{Iterative improvements from GLD to \methodname} on the full SyncFix test set. Res.: training and inference resolution. 
  Rows up to decoder adaptation use GLD's level-1 latent. 4 references used in all except the last row. Each row uses its own fine-tuned decoder.}
  \resizebox{\columnwidth}{!}{
\small
\setlength{\tabcolsep}{3pt}
\begin{tabular}{lccccc}
\toprule
Model & Res. & PSNR$\uparrow$ & SSIM$\uparrow$ & LPIPS$\downarrow$ & DSim$\downarrow$ \\
\midrule
\multicolumn{6}{l}{\emph{Scored at half resolution ($504{\times}280$)}} \\
GLD (no render) & 504 & 17.17 & .527 & .289 & .138 \\
+ fine-tune, render as condition & 504 & 18.85 & .595 & \underline{.242} & \underline{.112} \\
+ start from render, one-step inference & 504 & \textbf{20.04} & \textbf{.640} & .246 & .153 \\
+ pixel loss & 504 & \underline{19.83} & \underline{.638} & \textbf{.212} & \textbf{.107} \\
\midrule
\multicolumn{6}{l}{\emph{Scored at full resolution ($960{\times}540$)}} \\
Pixel-loss model above, output resized & 504 & 19.32 & .621 & .360 & .120 \\
+ train at full resolution & 952 & 20.00 & .656 & .312 & .146 \\
+ decoder adaptation & 952 & 19.97 & .651 & .276 & .105 \\
Summed latent, no warp or maps & 952 & 20.12 & .658 & .270 & .098 \\
Summed latent, with warp and maps & 952 & \underline{20.34} & \underline{.667} & \underline{.262} & \underline{.094} \\
+ 8 references at test & 952 & \textbf{20.44} & \textbf{.669} & \textbf{.261} & \textbf{.091} \\
\bottomrule
\end{tabular}
}
  \label{tab:ladder}
\end{table}

\begin{table}[t]
  \centering\footnotesize
  \caption{\textbf{Warp as conditioning or as the bridge's start}. Bridges trained from the same checkpoint for 4k steps at $952{\times}532$ without the pixel stage or decoder fine-tuning, decoded via the base decoder, scored at $960{\times}540$. Source: where the bridge starts (warp, render in holes: the warp where it covers the target, the render elsewhere). Conditioning: slots besides the reference views. Maps: the five reliability maps.}
  \resizebox{\columnwidth}{!}{\setlength{\tabcolsep}{2.5pt}
\begin{tabular}{lllcccc}
\toprule
Source & Conditioning & Maps & PSNR$\uparrow$ & SSIM$\uparrow$ & LPIPS$\downarrow$ & DSim$\downarrow$ \\
\midrule
render & -- & -- & \underline{20.32} & \underline{.668} & .332 & .163 \\
warp, render in holes & warp & \checkmark & 19.81 & .648 & .349 & .176 \\
warp, render in holes & render & -- & 20.21 & .660 & \underline{.330} & \underline{.161} \\
render & warp (ours) & \checkmark & \textbf{20.52} & \textbf{.676} & \textbf{.322} & \textbf{.153} \\
\bottomrule
\end{tabular}
}
  \label{tab:warpuse}
\end{table}

\paragraph{Warps}
We test how our refiner should receive our warps: as a conditioning input or as the bridge's starting point (\cref{tab:warpuse}).
Additionally conditioning on the warp with the render latent at the source raises PSNR from 20.32 to 20.52\,dB over the same model without a warp.
As the bridge starting point, the warp generally achieves a lower PSNR than starting the bridge at the render. With only the render as conditioning, starting from the warp gives 20.21\,dB. We thus choose the render latent as the source of our latent bridge, and only utilize the warps in the conditioning slot of our refiner input.

\section{Limitations and Conclusion}
\label{sec:conclusion}
\paragraph{Limitations}
\methodname~is slower than SyncFix at inference time. Our method takes 2.28\,s per view with 4 references and 5.74\,s with 8, against SyncFix inference speed of 0.81\,s per view, on one RTX A5000. Note that with 4 reference views our method achieves nearly the same image quality as with 8 (20.34 vs.\ 20.44\,dB, \cref{tab:main}) at less than half the time.
In addition, our method's outputs sometimes show a 14-pixel grid pattern from the latent tokens (\supp{sec:supp_waffle}).
Moreover, the released checkpoint's camera encoding fails when focal lengths differ across views or are longer than in our DL3DV training data. A normalized encoding at inference time and fine-tuning with zoom augmentation mitigate these failure cases (\supp{sec:supp_failures,sec:supp_zoomaug}).
Finally, the warp inherits any depth error that no other training view contradicts, since the empty-space test cannot detect it.

\paragraph{Conclusion}
\methodname~repairs sparse-view 3DGS renders in one refiner step in a geometric foundation model latent space.
Our method conditions on the nearest training views and on a warp of all training views into the target camera, which gives the refiner pixel-aligned evidence where a training view saw the surface in the target view.
This additional conditioning keeps the repair more faithful to the true scene. \methodname~is the best on every image-quality, geometry and semantic metric on our DL3DV test set and leads the next best published baseline in PSNR on six datasets not seen in training.

\section*{Acknowledgements}
This research is based upon work supported by the Office of the Director of National Intelligence (ODNI), Intelligence Advanced Research Projects Activity (IARPA), via IARPA R\&D Contract No. 140D0423C0076. The views and conclusions contained herein are those of the authors and should not be interpreted as necessarily representing the official policies or endorsements, either expressed or implied, of the ODNI, IARPA, or the U.S. Government. The U.S. Government is authorized to reproduce and distribute reprints for Governmental purposes notwithstanding any copyright annotation thereon.     %
\phantomsection\label{llm:start}\hypertarget{llmrefs}{}\pdfbookmark[0]{LLM usage statement and references}{llmrefs}
\section*{LLM Usage Statement}

We used Claude (Anthropic), accessed through the Claude Code command-line tool, in the following parts of this work. No other LLMs or generative AI tools were used. The authors take full responsibility for all content of this paper.

\textit{Code and experiments.} Claude assisted in writing and debugging a substantial part of our training, evaluation
and data-processing code. 
The authors designed the experiments and reviewed the code, configurations and outputs.

\textit{Writing, tables and figures.} Claude edited text in all sections of the paper and the supplementary material, including captions, and checked grammar, spelling and the consistency of numbers between text and tables. It generated the tables from our result files and helped produce figures, including the assembly of qualitative panels from the outputs of the evaluated methods and diagram drawings. The authors directed, edited and approved all text, tables and figures.

\textit{Ideation.} The research direction and the method are the authors'. Claude proposed some experimental variants and sanity checks for the evaluation method and drafted summaries of results. The authors decided which to pursue and verified all conclusions.

{
    \small
    \bibliographystyle{ieeenat_fullname}
    \bibliography{main}
}
\label{refs:end}
\fi

\ifshowsupp

\clearpage
\twocolumn[{\centering\Large\textbf{\thetitle}\\\vspace{0.5em}Supplementary Material\\\vspace{1.0em}\par}]
\newcommand{\suppfigw}{\textwidth}
\newcommand{\suppfigh}{0.47\textheight}
\extrafloats{200}
\makeatletter\let\supp@origresizebox\resizebox\newsavebox\supp@rbox\def\supp@bang{!}%
\renewcommand{\resizebox}[3]{\def\supp@w{#1}\ifx\supp@w\supp@bang\supp@origresizebox{#1}{#2}{#3}\else\sbox\supp@rbox{#3}\ifdim\wd\supp@rbox>#1\supp@origresizebox{#1}{#2}{\usebox\supp@rbox}\else\usebox\supp@rbox\fi\fi}%
\makeatother
\input{sec/X_suppl_refs}
\newcommand{\subsetmark}{\ensuremath{^\diamond}}
\newcommand{\subsetnote}{\subsetmark{}Test subset of \cref{sec:supp_subset}.}
\appendix
\suppsectionlabels 
\setcounter{figure}{0}\setcounter{table}{0}
\renewcommand{\thefigure}{S\arabic{figure}}\renewcommand{\thetable}{S\arabic{table}}
\renewcommand{\theHfigure}{S\arabic{figure}}\renewcommand{\theHtable}{S\arabic{table}}
\setcounter{equation}{0}\renewcommand{\theequation}{S\arabic{equation}}\renewcommand{\theHequation}{S\arabic{equation}}
References of the form ``Appendix~X'' in the main paper point to the sections below. In this supplement, sections, tables, figures and equations without an appendix letter or an ``S'' (\eg \cref{sec:warps}, \cref{tab:main}, \cref{eq:bridge}) refer to the main paper.
Appendix~\ref{sec:supp_impl} gives further implementation details: the latent space and the network architecture, the choice of references, the warp, training and inference.
Appendices~\ref{sec:supp_data} and~\ref{sec:supp_protocol} describe the evaluation data, the baselines and the metrics.
Appendices~\ref{sec:supp_syncfix}--\ref{sec:supp_results} give more results on the DL3DV test set, the comparison with FixAnything and the 3DGS refit.
Appendix~\ref{sec:supp_zs} gives all zero-shot results.
Appendix~\ref{sec:supp_controls} tests SyncFix given our warp and the consistency of the outputs across passes.
Appendix~\ref{sec:supp_abl} further ablates our design choices.
Appendix~\ref{sec:supp_failures} analyzes the failure cases, including the token-grid texture, and shows that a normalized camera encoding and zoom augmentation during training remove most of the failures at long and varying focal lengths. 

\startcontents[supp]
\printcontents[supp]{l}{1}{\setcounter{tocdepth}{2}}

\section{Implementation Details}
\label{sec:supp_impl}
All images are processed at $H{\times}W=532{\times}952$, a multiple of the 14-pixel patch (the $960{\times}540$ frames are center-cropped to that aspect ratio and resized, with the intrinsics rescaled), which gives $38{\times}68$ latent tokens per view.

\nocite{yu2024repa}

\subsection{Latent Space, Denoiser and Decoder}
\label{sec:supp_arch}
\nbf{Encoder and latent}
The summed latent of \cref{eq:latent} has 1536 channels per token, in the feature format of \citet{jang2026repurposing}. Its per-channel statistics are computed once on clean training views.

\nbf{Denoiser}
As in GLD, $v_\theta$ has a DDT-style decoder head \cite{wang2025ddtdecoupleddiffusiontransformer}. Each slot's input concatenates its conditioning latent and its state latent along the channels, and the conditioning of the target slots is left blank (\cref{sec:bridge}).

\nbf{Pass layout}
A pass has $M$ reference slots, $N$ warp slots and $N$ target slots (\cref{sec:bridge}). The patch embedding of the reliability maps uses $14{\times}14$ patches. Training uses $M{=}4$ and $N{=}4$, giving 12 slots per forward pass. At test time we split each pass of \citet{li2026syncfix} into groups of at most 4 targets. The targets of a group share their references. Each group is refined in calls of 2 targets with 4 references, or of 1 target with 8 references (all training views when $K\le8$). The scored runs and the timing protocol use the same layout (\cref{sec:supp_infer}).

\nbf{Decoder}
$\mathcal D_\psi$ (\cref{sec:latent}) is a ViT-XL decoder that maps the latent tokens of a $532{\times}952$ image directly to pixels. It starts from the pretrained MAE decoder, with a new input projection initialized from its existing ones. We train it on clean latents of training views for 40k steps at $280{\times}504$ resolution, then 20k at $532{\times}952$ resolution. Finally, we adapt it to the refiner's latents (\cref{sec:supp_train}).

\subsection{Reference Views}
\label{sec:supp_refs}
This section makes the reference rule of \cref{sec:warps} precise. For a target camera $\pi$, we rank the training views $k=1,\dots,K$ by
\begin{equation}
  \delta(\pi,\pi_k)=\frac{\|\mathbf C-\mathbf C_k\|}{\bar d}+\big(1-\mathbf f^\top\mathbf f_k\big),
  \label{eq:supp_refdist}
\end{equation}
where $\mathbf C$ and $\mathbf C_k$ are the camera centers of the target and of training view $k$, $\mathbf f$ and $\mathbf f_k$ are their unit viewing directions, and $\bar d$ is the median distance between the centers of two training cameras. The first term is the distance between the cameras relative to the scale of the scene. The second term is zero when both cameras look in the same direction and grows with the angle between them. The targets of a pass then take turns picking the training view with the smallest $\delta$ that is not yet taken, until $M$ references are chosen.

\subsection{Warps}
\label{sec:supp_warp}
\label{sec:supp_method_warp}
This section details the warp of \cref{sec:warps}. Predicted depth is inaccurate and the training views see occluders from different sides, so two views can put different surfaces at the same target pixel. The warp therefore picks one surface per pixel, finds the views that see it and blends their colors, in the following steps (\cref{fig:warp_construction}). Most of these steps come from classical image-based rendering.
\begin{enumerate}[leftmargin=*,itemsep=1pt,topsep=2pt]
  \item We predict a depth map for every training view with DA3 \cite{depthanything3} and rescale all of them by one shared factor, so that the views agree in scale.
  \item We project each view's depth into the target camera and keep the nearest point at each pixel in a z-buffer, which gives every target pixel one depth proposal per view.
  \item We take as the target depth the nearest proposal that passes the empty-space test, which removes a proposal when another view sees through it \cite{Merrell2007RealTimeVF}.
  \item We find the views that see the resulting surface point, with a visibility test whose tolerance grows with the depth slope, as in shadow mapping \cite{douShadowMapping2014}.
  \item We blend the colors of these views with learned weights. As in Unstructured Lumigraph Rendering \cite{Buehler2001ULR}, the weights depend on blending cues, such as the angle between the rays, how much a view is magnified and how close the pixel is to the view's image border. Instead of fixed formulas, a small convolutional network learns the weights from these cues, following \citet{deepblending}.
  \item We fill the pixels that no view sees with push-pull interpolation \cite{Gortler1996}.
  \item We compute five reliability maps that mark where the warp can be trusted, and pass them to the refiner together with the warp.
\end{enumerate}
The paragraphs below give the details of each step.

\nbf{Depth scale}
DA3 receives the training images together with their cameras, so its depth maps are already close to the scene's scale. We refine one scale factor shared by all views. For each candidate scale, we reproject every fourth pixel of each view into every other view and measure the color difference. The difference is capped at 0.02 per pixel, so that a few consistent pixels cannot decide the scale. We search the scale coarse to fine in $[\tfrac12,2]$, and the correction is small. If DA3 fails with the given cameras, we run it without cameras and search a wider range.

\nbf{Target depth}
This paragraph and the next give the constants and the reasoning behind the two tests of \cref{eq:tests}. A proposal fails the empty-space test \cite{Merrell2007RealTimeVF} if another view sees more than 8\% beyond its 3D point ($\tau{=}0.08$). The target depth $d^\star$ is the nearest proposal that passes, or the median proposal if none passes. A regular z-buffer keeps floaters in front of the surface since one wrong depth map is enough to create an artifact. On the other hand, a median would bias the depth toward the background. Small gaps are then closed with the smallest neighboring depth. Finally, a $7{\times}7$ median filter smooths $d^\star$, which removes depth errors that pass the empty-space test.

\nbf{Visibility}
A view sees the surface point at depth $d^\star$ if the point projects inside its image and lies at most a margin behind the view's own depth, as in shadow mapping \cite{douShadowMapping2014}. The margin is $(\beta+\kappa\gamma)$ times the point's depth, with $\beta{=}0.2$, $\kappa{=}8$ and $\gamma=\|\nabla D\|/D$ the view's relative depth slope at that pixel. The margin grows with the slope, so that surfaces seen at a grazing angle do not occlude themselves. Each view that sees the point gives its color there as a \emph{candidate}.

\nbf{Combining the views}
\Cref{sec:supp_warp_abl} compares four ways to turn the candidate colors into one color. The \emph{nearest view} rule copies the visible view with the smallest $\delta$ (\cref{eq:supp_refdist}). \emph{Hard choice} copies the view the learned chooser scores highest. Our \emph{soft blend} weights the visible views by a softmax of the chooser's scores. The \emph{oracle} copies the view closest to the ground truth. It is an upper bound that the model cannot use. ``No warp'' denotes a model trained without warp slots.

\nbf{Chooser inputs}
The chooser computes the weights $\omega_k$ of \cref{eq:warp}. For each view at each target pixel, it gets 23 features in five groups. The input ablation of \cref{tab:supp_chooser} removes one group at a time.
\begin{enumerate}[leftmargin=*,itemsep=1pt,topsep=2pt]
  \item \emph{visibility}: whether the view passes the visibility test.
  \item \emph{pose}: how close the view's camera is to the target camera, by rank, distance and viewing direction. Nearby cameras see the surface from a similar angle and with similar lighting.
  \item \emph{depth}: whether the view's own depth agrees with the surface point (disagreement indicates an occlusion or a depth error), whether the pixel lies on a depth edge, whether $d^\star$ was interpolated, and how far the surface is.
  \item \emph{resampling}: how the view's pixels are resampled into the target (magnification and its anisotropy from the plane-induced homography, the angle between the two rays, the view's local detail and the distance to its border). A stretched or grazing view gives a blurred or smeared color.
  \item \emph{color}: how many views see the pixel, how far the view's color is from the others' (an outlier is likely occluded or inaccurate), and its luminance (exposure differences between photographs).
\end{enumerate}
Features of views that do not see the pixel are zero.
\Cref{fig:supp_cues} shows every feature for one target view, and the project page's warp construction visualization shows the chooser's weight for each view.

\begin{figure*}[tbp]
  \centering
  \includegraphics[width=\suppfigw,height=\suppfigh,keepaspectratio]{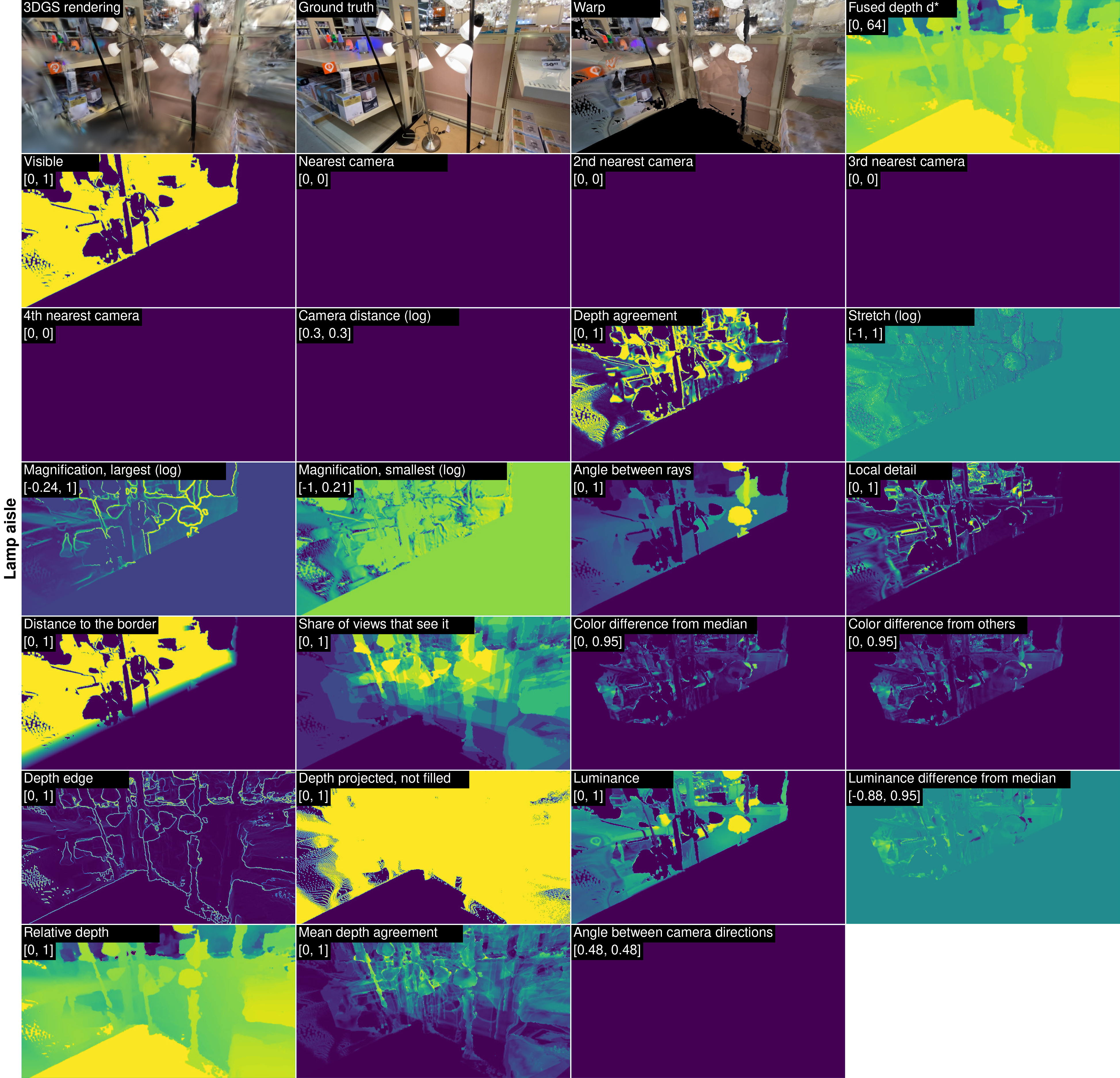}
  \caption{\textbf{The chooser's inputs} for one test view. The top row shows the render, the ground truth, the warp before hole filling and the target depth $d^\star$. The other maps are the 23 features of the view with the largest total weight, each normalized to the range in brackets.}
  \label{fig:supp_cues}
\end{figure*}

\nbf{The chooser network and its training}
The chooser is a small convolutional network of 34{,}401 parameters that scores each visible view at each pixel. A shared two-layer network encodes each view's features. Their mean over the visible views is added as context, following Deep Sets \cite{zaheer2018deepsets}, so the chooser works for any number of views. With $\mathcal V(\mathbf p)$ the views that see pixel $\mathbf p$, $\mathbf c_k$ the color of view $k$ there and $g_k$ its score, the warp and the training loss are
\begin{equation}
  \begin{aligned}
    W(\mathbf p)&=\textstyle\sum_{k\in\mathcal V(\mathbf p)}\omega_k\mathbf c_k,\qquad \omega_k=\frac{e^{g_k}}{\sum_{j\in\mathcal V(\mathbf p)}e^{g_j}},\\
    \mathcal L_\phi&=\|W-Y\|_1-0.3\log\omega_{k^\circ},
  \end{aligned}
  \label{eq:supp_blend}
\end{equation}
where $Y$ is the ground-truth image and $k^\circ$ the oracle view. We train the chooser once, before the refiner, on 300 samples of the training split, with 4--16 views per sample.

\nbf{Holes}
Pixels with no depth or no visible view are \emph{uncovered}. As in \cref{sec:warps}, we fill them by push-pull interpolation \cite{Gortler1996}, which gives each uncovered pixel the mean covered color of the smallest block around it that contains covered pixels. \Cref{sec:supp_fill} compares it with the feed-forward in-painter LaMa \cite{suvorov2021resolutionrobustlargemaskinpainting}, the diffusion in-painter FLUX.1 Fill [dev] \cite{flux2024} and a variant of FLUX.1 Fill that also sees the best-matching training view next to the warp.

\nbf{Reliability maps}
Each warp comes with five maps, all zero at uncovered pixels (\cref{fig:supp_side}). They give (i) whether a pixel's depth was filled rather than projected, (ii) the fraction of views that see it, (iii) how much their colors disagree, (iv) the surface depth relative to the median depth and (v) how much the visible views are magnified. 

\begin{figure*}[tbp]
  \centering
  \includegraphics[width=\suppfigw,height=\suppfigh,keepaspectratio]{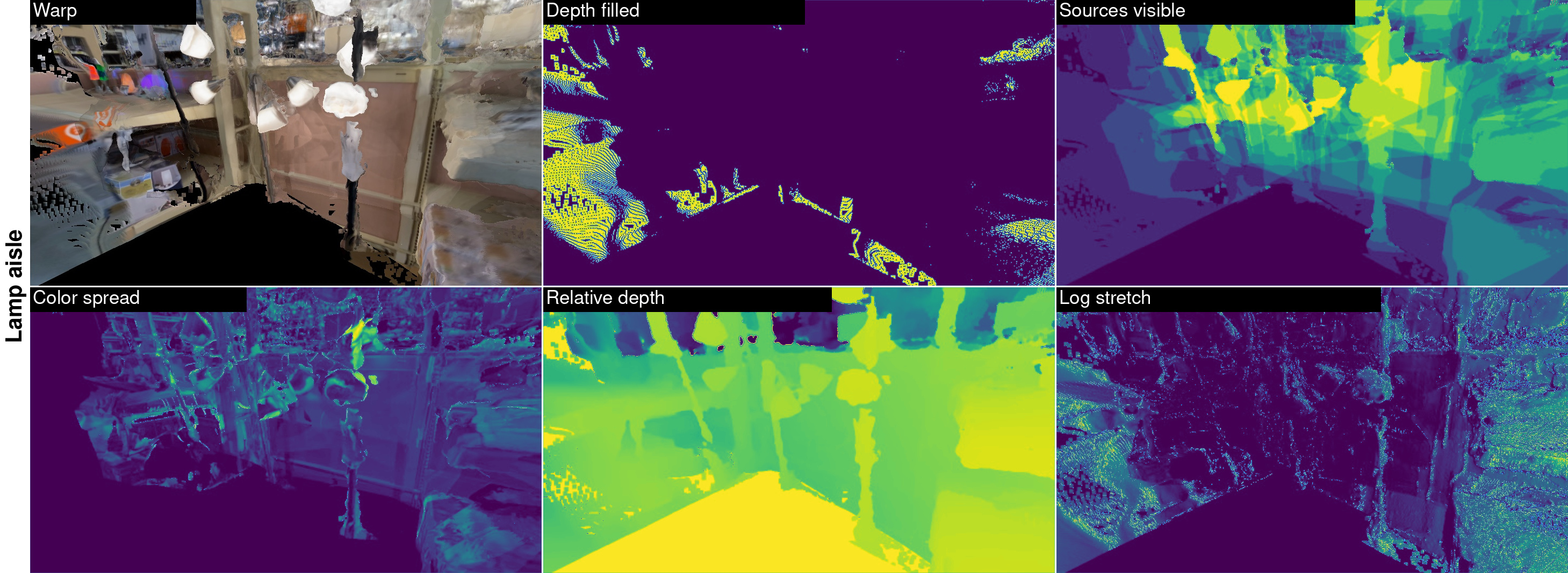}
  \caption{\textbf{The five reliability maps} for the view of \cref{fig:supp_cues}. The warp is shown at the top left.}
  \label{fig:supp_side}
\end{figure*}

\subsection{Training}
\label{sec:supp_train}
\nbf{Bridge}
We train the bridge of \cref{sec:bridge} with AdamW without weight decay, a constant learning rate of $5{\cdot}10^{-5}$ after 500 warm-up steps and a batch of 8 passes. The EMA decay is 0.9995, and camera dropout is 0.1. Training first runs at $280{\times}504$. It then runs for 28k steps at full resolution with the summed-layer latent and the warp. The no-warp control of \cref{tab:ladder} follows the same schedule without a warp in any stage.

\nbf{Pixel stage}
The pixel stage runs for 600 steps. Its loss (\cref{eq:pixloss}) combines LPIPS \cite{zhang2018unreasonableeffectivenessdeepfeatures} with the VGG \cite{simonyan2015deepconvolutionalnetworkslargescale} backbone ($\lambda_\text{lp}=10$), $L_1$ and $1-$SSIM. Two targets per pass are decoded, and the losses are applied at all four training time steps. The learning rate is $2{\cdot}10^{-5}$ and the EMA decay is 0.999.

\nbf{Decoder adaptation}
\label{sec:supp_method_dec}
In the third stage (\cref{sec:pixel}), $\theta$ is frozen and the decoder is fine-tuned for 7.5k steps on refiner latents $\hat{\mathbf x}_1$ of the training targets,
\begin{equation}
  \psi^\star=\argmin_\psi\ \mathbb E\big[\|\hat Y_\psi-Y\|_1+\lambda_\text{lp}\,\mathrm{LPIPS}(\hat Y_\psi,Y)+\lambda_\text{adv}\,\mathcal L_\text{adv}(\hat Y_\psi)\big],
  \label{eq:decft}
\end{equation}
\supptoplabel{eq:decft}%
with $\hat Y_\psi=\mathcal D_\psi(\hat{\mathbf x}_1)$. Training the decoder in its own stage gives it a fixed input distribution. Half of the batches use refiner latents and half use clean latents. The discriminator works on frozen DINO features and starts at step 1k. Its weight $\lambda_\text{adv}$ is set adaptively, as in prior work \cite{esser2021tamingtransformershighresolutionimage,zheng2025diffusiontransformersrepresentationautoencoders}.

\subsection{Inference}
\label{sec:supp_infer}

At inference (\cref{eq:onestep}) we use the EMA weights and $M=8$ references (\cref{sec:supp_refs}). The times per view in the main paper are measured on one RTX A5000 over 50 views. These are 10 SyncFix passes of 5 targets after a warm-up pass, with the model loaded once. The single DiT step takes about half of the time (\cref{tab:supp_runtime}). With 8 references, the decoder also decodes the reference and warp slots in this measurement. Decoding only the targets gives the same outputs up to numerical precision and takes 4.16\,s per view.

\begin{table}[htbp]
  \centering\footnotesize
  \caption{\textbf{Runtime by stage} in seconds per view on one RTX A5000. The stages come from a separate profiling run and do not add up exactly to the wall time.}
  \resizebox{\columnwidth}{!}{\setlength{\tabcolsep}{4pt}
\begin{tabular}{lcc}
\toprule
Stage & 4 refs. & 8 refs. \\
\midrule
DA3 depth of the training views & 0.24 & 0.28 \\
Warp (projection, tests, blending) & 0.14 & 0.16 \\
DA3 encoding of all slots & 0.30 & 0.69 \\
DiT, one step & 1.17 & 2.52 \\
RGB decoder & 0.22 & 1.75 \\
Loading and saving images & 0.36 & 0.43 \\
\midrule
Wall time (this run) & 2.23 & 5.67 \\
\bottomrule
\end{tabular}
}
  \label{tab:supp_runtime}
\end{table}

\section{Evaluation Data}
\label{sec:supp_data}
\label{sec:supp_split}
\label{sec:supp_data_syncfix}

\nbf{The DL3DV test set}
The DL3DV test set of \cref{sec:setup} is the test set of SyncFix \cite{li2026syncfix}, which is not public and which its authors shared with us. For each scene and each $K$, the test set has three different choices of the $K$ training views, each with its own 3DGS fit.

\nbf{Test subset}
\label{sec:supp_subset}
We use a fixed subset of 2{,}306 target views wherever an evaluation is too costly to run on all 41{,}078 views. We use it for the metrics that are slow to compute, namely MEt3R and KID. We also use it for methods and model variants that are slow to run or had to be retrained, namely FixAnything, SyncFix given our warp, the fine-tuned GLD, the warp, chooser and hole-filling comparisons, the design studies and zoom augmentation. A pass is a group of up to five consecutive target views that are refined together (\cref{sec:setup}). To build the subset, we pick 3 passes at random with a fixed seed for each scene and each $K$, which gives 480 passes. The subset covers all 40 scenes, all three choices of training views and both iteration counts. Tables, blocks and rows marked \subsetmark{} use this subset, and every method in them is scored on the same views.

\section{Evaluation Protocol, Baselines and Metrics}
\label{sec:supp_protocol}

\nbf{Evaluation protocol}
Every method gets the same inputs: each target's render and training views of the 3DGS reconstruction. All outputs are scored at $960{\times}540$ against the ground-truth frames, with the same code on the same views. Outputs at another resolution are resized via area resampling. Ours ($532{\times}952$) is resized back, with the few border pixel rows it does not cover taken from the render. Each of our models is a single training run.

\nbf{Baselines}
\Cref{sec:setup} introduces the baselines. Below, we describe how we run each of them.
\begin{itemize}[leftmargin=*,itemsep=1pt,topsep=2pt]

  \item \emph{SyncFix} \cite{li2026syncfix}: the checkpoint behind its paper and its later released official checkpoint, with its public inference code (one step at $540{\times}960$) and the reference stored with each sample. We also run it with \methodname's 8 references.
  \item \emph{Difix3D+} \cite{wu2025difix3d}: the released reference-conditioned model, on each target separately in one step, with SyncFix's reference, which is the nearest training view.
  \item \emph{GenRec} \cite{celen2026genrec}: released weights with its DL3DV settings, from the 2 training views nearest the targets (it takes 1--2 inputs) and at most 2 targets per call. It generates the targets from these views without the render.
  \item \emph{FixAnything}\cite{vuong2026fixanything}: the released video model with the FixAnything LoRA (50 steps, 61 frames at $832{\times}480$). It restores a video, so for each group of targets we build a 61-frame clip along the capture path whose clean frames are exactly \methodname's 8 references and whose other frames are degraded renders. Outputs are pasted back into the render's frame.
  \item \emph{GeoQuery} \cite{cao2026geoquerygeometryquerydiffusionsparseview}: the released code and checkpoint, applied once to each render with one training view as in its refinement loop.
\end{itemize}

\nbf{Metrics}
\label{sec:supp_metrics}
The main paper defines the metrics (\cref{sec:setup}). All of them are computed per view and then averaged. SSIM uses an $11{\times}11$ Gaussian window, and DreamSim~\cite{fu2023dreamsim} uses the released ensemble. FID~\cite{parmar2021cleanfid} and KID~\cite{binkowski2021demystifyingmmdgans} compare all outputs of a method with all ground-truth views, using clean-fid. A pixel counts as observed when some training view sees it under our visibility test. MEt3R~\cite{asim2026met3rmeasuringmultiviewconsistency} compares features after lifting two consecutive outputs to 3D, and lower is more consistent. s/view is the time per output view on one RTX A5000 with the model loaded, and NFE is the number of network evaluations.

\section{Additional Results on the DL3DV Test Set}
\label{sec:supp_syncfix}

\nbf{Geometry, semantics and consistency}
\label{sec:supp_beyond}
\Cref{tab:main} of the main paper reports geometry, semantics, PSNR by region, cross-view consistency and runtime on all 41{,}078 views. \Cref{tab:beyond} adds what we measured only on the test subset. \Cref{tab:supp_sftbyk} gives every method and metric at each number of training views $K$. MEt3R finds \methodname's outputs as consistent as SyncFix's within a pass, and KID is lowest for \methodname. The gain over SyncFix is largest where a training view sees the target. Where none of the training views see the target pixels, our approach still beats the baselines (\cref{fig:supp_unobs}).

\nbf{3DGS refit}
We also refit 3DGS with each method's refined views, using the progressive 3D update of Difix3D+ for every method. The refit with \methodname's views is the most accurate, and it is better than both other refits on all 39 scenes (\cref{tab:supp_down3dgs}). We follow the released code of Difix3D+ and fit 3DGS on the $K{=}6$ training views of 39 scenes (the 40th has a single distinct training view so is not a valid scene to evaluate on). From 3k iterations onward, cameras move step-by-step from the nearest training camera toward each target. Each method refines the renders at these cameras, and the refined images serve as extra training views. The first row of \cref{tab:supp_down3dgs} uses the same schedule without them. All refits are scored on 1{,}903 frames that are neither training views nor targets.

\begin{table}[htbp]
  \centering\footnotesize
  \caption{\textbf{Consistency, distribution and cost}\subsetmark{} on the test subset, for the measurements that are not in \cref{tab:main}. S/view is the time per view on one RTX A5000, and NFE is the number of network evaluations per view. As in all tables, bold marks the best value and underline the second best. Only the refiners are ranked. \subsetnote}
  \resizebox{\columnwidth}{!}{\setlength{\tabcolsep}{3pt}
\begin{tabular}{lcccc}
\toprule
Method & MEt3R$\downarrow$ & KID$\times10^3\downarrow$ & s/view$\downarrow$ & NFE \\
\midrule
3DGS render & .270 & 44.29 & -- & -- \\
Difix3D+, 1 ref. & .285 & 1.95 & \underline{1.87} & 1 \\
GenRec, 2 refs. & .252 & 1.20 & 3.43 & 30 \\
SyncFix, 1 ref./view & .240 & 1.33 & \textbf{0.81} & 1 \\
\methodname, 4 refs. & \textbf{.232} & \underline{1.00} & 2.28 & 1 \\
\methodname, 8 refs. & \underline{.234} & \textbf{0.99} & 5.74 & 1 \\
\bottomrule
\end{tabular}
}
  \label{tab:beyond}
\end{table}

\begin{table}[tbp]
  \centering\footnotesize
  \caption{\textbf{DL3DV test set by $K$.} The table gives every method and metric on all test views at each $K$. Values are ranked at each $K$.}
  \resizebox{\columnwidth}{!}{\small
\setlength{\tabcolsep}{2.5pt}
\begin{tabular}{lrcccc}
\toprule
Method & $n$ & PSNR$\uparrow$ & SSIM$\uparrow$ & LPIPS$\downarrow$ & DSim$\downarrow$ \\
\midrule
\multicolumn{6}{l}{\emph{$K=6$ training views}} \\
3DGS render & 12{,}002 & 15.51 & .573 & .503 & .364 \\
Difix3D+, 1 ref. & 12{,}002 & 15.78 & .548 & .381 & .187 \\
SyncFix, 1 ref./view & 12{,}002 & 17.25 & .559 & \underline{.325} & .141 \\
\methodname, 4 refs. & 12{,}002 & \underline{19.61} & \underline{.645} & \textbf{.283} & \underline{.109} \\
\methodname, 8 refs. & 12{,}002 & \textbf{19.67} & \textbf{.646} & \textbf{.283} & \textbf{.107} \\
\midrule
\multicolumn{6}{l}{\emph{$K=8$ training views}} \\
3DGS render & 10{,}766 & 16.36 & .601 & .465 & .310 \\
Difix3D+, 1 ref. & 10{,}766 & 16.62 & .577 & .345 & .153 \\
SyncFix, 1 ref./view & 10{,}766 & 17.93 & .578 & .296 & .115 \\
\methodname, 4 refs. & 10{,}766 & \underline{20.24} & \underline{.664} & \underline{.263} & \underline{.092} \\
\methodname, 8 refs. & 10{,}766 & \textbf{20.34} & \textbf{.666} & \textbf{.262} & \textbf{.090} \\
\midrule
\multicolumn{6}{l}{\emph{$K=10$ training views}} \\
3DGS render & 9{,}692 & 17.00 & .624 & .440 & .279 \\
Difix3D+, 1 ref. & 9{,}692 & 17.21 & .597 & .320 & .139 \\
SyncFix, 1 ref./view & 9{,}692 & 18.41 & .593 & .280 & .108 \\
\methodname, 4 refs. & 9{,}692 & \underline{20.71} & \underline{.679} & \underline{.253} & \underline{.088} \\
\methodname, 8 refs. & 9{,}692 & \textbf{20.84} & \textbf{.681} & \textbf{.252} & \textbf{.086} \\
\midrule
\multicolumn{6}{l}{\emph{$K=12$ training views}} \\
3DGS render & 8{,}618 & 17.62 & .640 & .416 & .248 \\
Difix3D+, 1 ref. & 8{,}618 & 17.81 & .614 & .300 & .125 \\
SyncFix, 1 ref./view & 8{,}618 & 18.80 & .602 & .265 & .096 \\
\methodname, 4 refs. & 8{,}618 & \underline{21.08} & \underline{.690} & \underline{.243} & \underline{.080} \\
\methodname, 8 refs. & 8{,}618 & \textbf{21.20} & \textbf{.692} & \textbf{.241} & \textbf{.077} \\
\midrule
\multicolumn{6}{l}{\emph{all sparsity levels}} \\
3DGS render & 41{,}078 & 16.53 & .607 & .460 & .306 \\
Difix3D+, 1 ref. & 41{,}078 & 16.76 & .581 & .340 & .154 \\
SyncFix, 1 ref./view & 41{,}078 & 18.02 & .581 & .294 & .117 \\
\methodname, 4 refs. & 41{,}078 & \underline{20.34} & \underline{.667} & \underline{.262} & \underline{.094} \\
\methodname, 8 refs. & 41{,}078 & \textbf{20.44} & \textbf{.669} & \textbf{.261} & \textbf{.091} \\
\bottomrule
\end{tabular}
}
  \label{tab:supp_sftbyk}
\end{table}

\nbf{Warp as conditioning or as the starting point}
\label{sec:supp_warpplace}
Since a warp is pixel-aligned with the target, the bridge could also start from the warp, or from a mix of warp and render, instead of from the render. We conduct an ablation study in \Cref{tab:supp_warpplace} to find the best mechanism of providing the warp to the refiner. We see that every variant that starts from the warp is worse than starting from the render at the same training step, and the gap grows with the number of training views. Thus, we choose to only condition on the warp and use the render latent as the source distribution of our latent bridge refiner.

\begin{table*}[tbp]
  \centering\footnotesize
  \caption{\textbf{Warp as conditioning or as the bridge's start} on all views of the DL3DV test set, with the base decoder and 4 references.}
  \setlength{\tabcolsep}{3pt}
\begin{tabular}{lccccc}
\toprule
Bridge start & Step & PSNR$\uparrow$ & SSIM$\uparrow$ & LPIPS$\downarrow$ & DSim$\downarrow$ \\
\midrule
\textit{Render (ours)} & 25k & \textbf{20.46} & \textbf{.674} & \textbf{.324} & \underline{.156} \\
Mix, 0.5 & 25k & \underline{20.05} & \underline{.662} & \underline{.328} & \textbf{.153} \\
\midrule
\textit{Render (ours)} & 26k & \textbf{20.47} & \textbf{.674} & .325 & \underline{.156} \\
Mix, $0.5\times$coverage & 26k & \underline{20.25} & \underline{.667} & .325 & \textbf{.153} \\
\midrule
\textit{Render (ours)} & 27k & \textbf{20.50} & \textbf{.675} & \textbf{.323} & \textbf{.154} \\
Mix, learned gate & 27k & \underline{19.94} & \underline{.653} & \underline{.346} & \underline{.174} \\
\midrule
\textit{Render (ours)} & 28k & \textbf{20.52} & \textbf{.676} & \textbf{.322} & \textbf{.153} \\
Pixel composite & 28k & \underline{19.81} & \underline{.648} & .349 & .176 \\
Mix, coverage & 28k & \underline{19.81} & \underline{.648} & \underline{.348} & \underline{.174} \\
\bottomrule
\end{tabular}

  \label{tab:supp_warpplace}
\end{table*}

\section{Additional Experiments}
\label{sec:supp_experiments}
\subsection{Repair Quality by Sparsity and across Views}
\label{sec:supp_exp_main}
The margin over SyncFix is nearly the same at every number of training views (\cref{fig:byk}). Project page video comparisons show that \methodname~also keeps the content of neighboring views consistent where Difix3D+ and SyncFix change it.

\begin{figure}[tbp]
  \centering
  \includegraphics[width=\columnwidth]{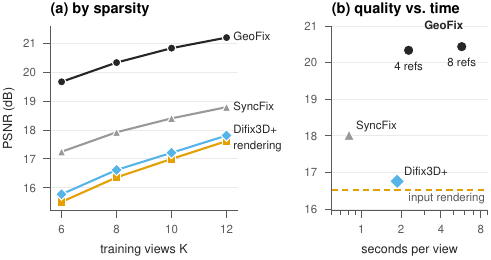}
  \caption{\textbf{(a) PSNR by number of training views $K$} on the full DL3DV test set, with 8 references for \methodname. \textbf{(b) PSNR vs.\ inference time per view} on one RTX A5000 (\cref{sec:supp_infer}). The dashed line is the input render.}
  \label{fig:byk}
\end{figure}

\subsection{Comparison with FixAnything}
\label{sec:fixanything}
FixAnything restores a video, so we provide it one as follows. We construct a 61-frame clip along the capture trajectory that starts and ends on \methodname's 8 references, with degraded renders everywhere else (\cref{tab:fixanything}). FixAnything's outputs are aligned with the ground truth but repaint content. This puts it below the input renders in PSNR, while it improves DreamSim. \methodname~is ahead of both on every metric. We also run FixAnything's own evaluation protocol and benchmark, in which every frame of a clip, the clean frames included, comes from one re-fit 3DGS model. There, FixAnything improves on the re-fit renders, and \methodname~is again ahead on the same target renders (\cref{tab:fixanything}, bottom). On FixAnything's own DL3DV benchmark, with the same clean views for both, \methodname~is ahead in PSNR, SSIM and LPIPS at every $K$ sparsity level (\cref{tab:supp_fa_bench}).

\begin{table}[tbp]
  \centering\footnotesize
  \caption{\textbf{FixAnything with matched references} (\cref{sec:fixanything}). In the top block, on the test subset, FixAnything's clean frames are \methodname's 8 references. The bottom block follows FixAnything's own protocol, in which every frame of a clip comes from one re-fit 3DGS model. Values are ranked within each block, without the input render. \subsetnote}
  \resizebox{\columnwidth}{!}{\setlength{\tabcolsep}{3pt}
\begin{tabular}{lcccc}
\toprule
Method & PSNR$\uparrow$ & SSIM$\uparrow$ & LPIPS$\downarrow$ & DSim$\downarrow$ \\
\midrule
\multicolumn{5}{l}{\emph{Test subset\subsetmark, \methodname's 8 references as clean frames}} \\
3DGS render (input) & 16.51 & 0.602 & 0.461 & 0.304 \\
FixAnything, our 8 refs. & \underline{15.84} & \underline{0.529} & \underline{0.506} & \underline{0.213} \\
\methodname, 8 refs. & \textbf{20.38} & \textbf{0.663} & \textbf{0.264} & \textbf{0.092} \\
\midrule
\multicolumn{5}{l}{\emph{FixAnything's protocol on the test subset\subsetmark: one re-fit 3DGS model per clip}} \\
3DGS render (re-fit) & 17.10 & 0.620 & 0.437 & 0.276 \\
FixAnything & \underline{17.78} & \underline{0.593} & \underline{0.404} & \underline{0.140} \\
\methodname, 8 refs. & \textbf{20.55} & \textbf{0.671} & \textbf{0.258} & \textbf{0.087} \\
\bottomrule
\end{tabular}
}
  \label{tab:fixanything}
\end{table}

\section{Additional Results}
\label{sec:supp_results}

\begin{table}[htbp]
  \centering\footnotesize
  \caption{\textbf{Downstream 3DGS.} 3DGS is refit with each method's refined views (\cref{sec:supp_beyond}) and scored on 1{,}903 held-out frames of 39 scenes unseen during training.}
  \resizebox{\columnwidth}{!}{\setlength{\tabcolsep}{3pt}
\begin{tabular}{lcccc}
\toprule
Method & PSNR$\uparrow$ & SSIM$\uparrow$ & LPIPS$_\text{VGG}\!\downarrow$ & DSim$\downarrow$ \\
\midrule
3DGS ($K$ views), same schedule & 16.60 & 0.563 & 0.458 & 0.279 \\
+ Difix3D+ views (1 ref.) & 18.12 & 0.616 & 0.408 & 0.159 \\
+ SyncFix views (1 ref./view) & \underline{18.94} & \underline{0.629} & \underline{0.405} & \underline{0.143} \\
+ \methodname~views (8 refs.) & \textbf{20.18} & \textbf{0.673} & \textbf{0.379} & \textbf{0.130} \\
\bottomrule
\end{tabular}
}
  \label{tab:supp_down3dgs}
\end{table}

\begin{table*}[tbp]
  \centering\footnotesize
  \caption{\textbf{FixAnything's own DL3DV benchmark} on its $832{\times}480$ crop. In the top block, both methods get the same clean views on our 3DGS fits. The middle block copies the numbers from FixAnything's paper. The bottom block uses the 3DGS-Enhancer renders that FixAnything's paper uses ($^\dagger$\,from 3DGS-Enhancer). The input render is not ranked.}
  \setlength{\tabcolsep}{2.5pt}
\begin{tabular}{lccccccccc}
\toprule
 & \multicolumn{3}{c}{$K=3$} & \multicolumn{3}{c}{$K=6$} & \multicolumn{3}{c}{$K=9$} \\
Method & PSNR$\uparrow$ & SSIM$\uparrow$ & LPIPS$\downarrow$ & PSNR$\uparrow$ & SSIM$\uparrow$ & LPIPS$\downarrow$ & PSNR$\uparrow$ & SSIM$\uparrow$ & LPIPS$\downarrow$ \\
\midrule
3DGS render & 13.03 & 0.368 & 0.551 & 14.65 & 0.429 & 0.453 & 16.54 & 0.511 & 0.373 \\
\multicolumn{10}{l}{\textit{Same 4 clean training views at $K{=}6,9$ (all 3 at $K{=}3$)}} \\
FixAnything & \underline{14.62} & \underline{0.441} & \underline{0.431} & \underline{16.59} & \underline{0.512} & \underline{0.344} & \underline{17.46} & \underline{0.540} & \underline{0.318} \\
\methodname & \textbf{16.03} & \textbf{0.483} & \textbf{0.384} & \textbf{18.04} & \textbf{0.555} & \textbf{0.298} & \textbf{19.15} & \textbf{0.599} & \textbf{0.263} \\
\multicolumn{10}{l}{\textit{Reported in FixAnything's paper}} \\
3DGS render$^\dagger$ & 10.97 & 0.248 & 0.567 & 13.34 & 0.332 & 0.498 & 14.99 & 0.403 & 0.446 \\
FixAnything & 15.18 & 0.452 & 0.408 & 17.65 & 0.561 & 0.289 & 19.76 & 0.632 & 0.269 \\
\multicolumn{10}{l}{\textit{3DGS-Enhancer's 3DGS (Inria code, 30k iterations), all $K$ training views clean}} \\
3DGS render & 11.20 & 0.287 & 0.583 & 13.69 & 0.379 & 0.474 & 15.56 & 0.449 & 0.405 \\
FixAnything, 50 steps & 14.13 & 0.424 & \underline{0.455} & 17.35 & 0.531 & \underline{0.301} & 19.09 & 0.601 & \underline{0.237} \\
FixAnything, 10 steps & \underline{14.31} & \underline{0.430} & 0.475 & \underline{17.60} & \underline{0.539} & 0.306 & \underline{19.38} & \underline{0.608} & 0.241 \\
\methodname & \textbf{15.64} & \textbf{0.470} & \textbf{0.403} & \textbf{18.41} & \textbf{0.570} & \textbf{0.286} & \textbf{19.97} & \textbf{0.628} & \textbf{0.236} \\
\bottomrule
\end{tabular}

  \label{tab:supp_fa_bench}
\end{table*}

\nbf{GLD at its own resolution}
Even when the released GLD is run and scored at its training resolution of $504{\times}280$, our half-resolution models fine-tuned from it significantly perform better (\cref{tab:supp_gld_halfres}). Run at our full resolution, which it was not trained for, it is worse on every metric. \Cref{tab:main} therefore uses its own resolution. Additionally, we find that fine-tuning GLD on the full resolution resolution alone does not close the gap either. We fine-tune GLD on our training data at $952{\times}532$, without the render, and see that it is then better than the released model on every metric but still below SyncFix and \methodname~(bottom of \cref{tab:supp_gld_halfres}).
\begin{table}[ht]
  \centering\footnotesize
  \caption{\textbf{GLD at its own resolution.} In the top block, all models are trained, run and scored at $504{\times}280$ on all test views, and neither of our two models is the final model. The middle block runs the released GLD at two resolutions and scores both at $960{\times}540$ on the 839 views that both runs cover. The bottom block fine-tunes GLD on our data at $952{\times}532$ without the render. All rows use 4 references. Values are ranked within each block. \subsetnote}
 
\resizebox{\columnwidth}{!}{\begin{tabular}{lcccc}
    \toprule
    Model & PSNR$\uparrow$ & SSIM$\uparrow$ & LPIPS$\downarrow$ & DSim$\downarrow$ \\
    \midrule
    Released GLD (references only) & 17.17 & .527 & .289 & .138 \\
    Ours: render start, pixel loss & 19.83 & .638 & \textbf{.212} & \textbf{.107} \\
    Ours: render start, warp & \textbf{20.23} & \textbf{.646} & .237 & .143 \\
    \midrule
    \multicolumn{5}{l}{\emph{Released GLD, 839 views}} \\
    Run at $504{\times}280$, output resized & \textbf{16.94} & \textbf{.546} & \textbf{.425} & \textbf{.157} \\
    Run at $952{\times}532$ & 13.98 & .461 & .498 & .194 \\
    \midrule
    \multicolumn{5}{l}{\emph{GLD fine-tuned without the render, test subset\subsetmark}} \\
    Released GLD, run at $504{\times}280$ & 16.86 & .539 & .421 & .149 \\
    Fine-tuned, 2k steps & 15.48 & .496 & .407 & .138 \\
    Fine-tuned, 5k steps & 17.11 & .547 & .347 & .127 \\
    Fine-tuned, 10k steps & 17.48 & .560 & .339 & .125 \\
    Fine-tuned, 20k steps & 17.58 & .563 & .334 & .124 \\
    Fine-tuned, 30k steps & 17.54 & .561 & .337 & .123 \\
    SyncFix & 18.00 & .576 & .294 & .116 \\
    \methodname, 4 references & \textbf{20.27} & \textbf{.661} & \textbf{.265} & \textbf{.094} \\
    \bottomrule
  \end{tabular}}
  \label{tab:supp_gld_halfres}
\end{table}

\begin{figure*}[tbp]
  \centering
  \includegraphics[width=\textwidth,height=0.62\textheight,keepaspectratio]{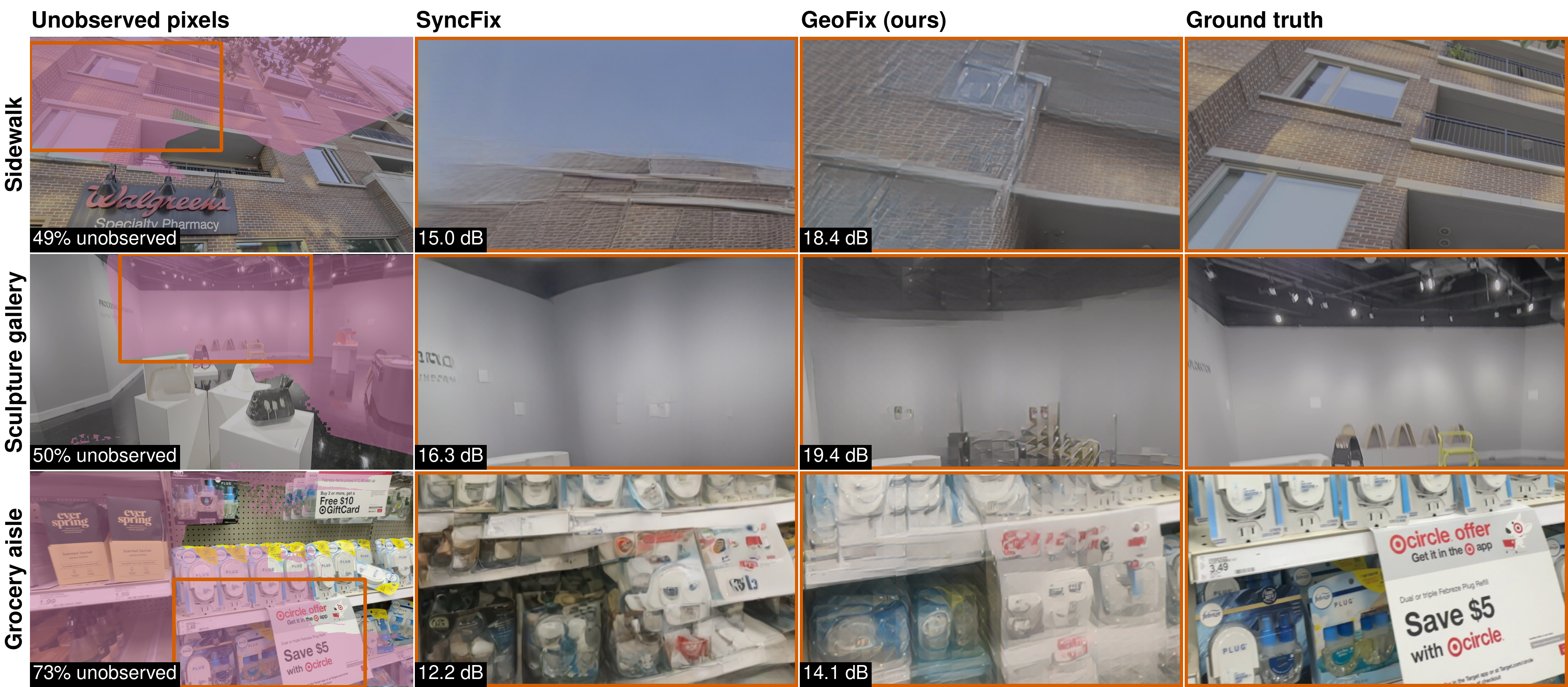}
  \caption{\textbf{Where no training view sees the target.} These are the three test views with the largest gain over SyncFix on unobserved pixels, among views with 25--75\% observed pixels. The left column tints the unobserved pixels of the ground truth, and the other columns show the boxed region at full resolution. The labels give the PSNR on unobserved pixels.}
  \label{fig:supp_unobs}
\end{figure*}

\section{Zero-Shot Evaluation}
\label{sec:supp_zs}

\subsection{Zero-Shot Generalization}
\label{sec:supp_exp_zs}
\nbf{All zero-shot results}
\Cref{tab:supp_zs_full} gives all metrics for the zero-shot sets of \cref{tab:zeroshot}. GLD saw the training split of RealEstate10K, and we only evaluate on its test split. Where the depth is wrong, the warp can leave ghosted copies (\cref{fig:zs_failure}).

\begin{table}[tbp]
  \centering\footnotesize
  \caption{\textbf{Zero-shot results with SyncFix given our references.} This is \cref{tab:zeroshot} with an extra SyncFix variant, shown in small type and not ranked, that gets \methodname's 8 references. $^\dagger$The training split of RealEstate10K, not these test clips, is in GLD's pretraining data. Only the refiners are ranked.}
  \resizebox{\columnwidth}{!}{
\setlength{\tabcolsep}{3pt}
\begin{tabular}{lccc}
\toprule
Method & PSNR$\uparrow$ & SSIM$\uparrow$ & LPIPS$\downarrow$ \\
\midrule

\multicolumn{4}{l}{\emph{Mip-NeRF~360} (9 scenes, 4{,}396 views)} \\

3DGS render & 17.06 & 0.527 & 0.459 \\
Difix3D+, 1 ref. & 16.91 & \underline{0.475} & 0.364 \\
SyncFix, 1 / our 8 refs. & \underline{16.96}\,/\,{\scriptsize 16.92} & 0.425\,/\,{\scriptsize 0.425} & \textbf{0.339}\,/\,{\scriptsize 0.337} \\
\methodname, 8 refs. & \textbf{18.07} & \textbf{0.499} & \underline{0.349} \\
\midrule
\multicolumn{4}{l}{\emph{NeRFBusters} (12 scenes, 1440 views)} \\
3DGS render & 14.49 & 0.535 & 0.606 \\
Difix3D+, 1 ref. & 14.63 & 0.492 & 0.503 \\
SyncFix, 1 / our 8 refs. & \underline{15.52}\,/\,{\scriptsize 15.46} & \underline{0.503}\,/\,{\scriptsize 0.504} & \textbf{0.458}\,/\,{\scriptsize 0.459} \\
\methodname, 8 refs. & \textbf{16.64} & \textbf{0.550} & \underline{0.465} \\
\midrule
\multicolumn{4}{l}{\emph{Tanks and Temples} (20 scenes, 20{,}932 views)} \\

3DGS render & 13.11 & 0.478 & 0.581 \\
Difix3D+, 1 ref. & 13.47 & 0.448 & 0.438 \\
SyncFix, 1 / our 8 refs. & \underline{14.67}\,/\,{\scriptsize 14.62} & \underline{0.468}\,/\,{\scriptsize 0.469} & \underline{0.387}\,/\,{\scriptsize 0.384} \\
\methodname, 8 refs. & \textbf{15.93} & \textbf{0.526} & \textbf{0.372} \\
\midrule
\multicolumn{4}{l}{\emph{Deep Blending} (17 scenes, 1292 views)} \\
3DGS render & 17.24 & 0.650 & 0.482 \\
Difix3D+, 1 ref. & 16.97 & 0.599 & 0.411 \\

SyncFix, 1 / our 8 refs. & \underline{17.03}\,/\,{\scriptsize 17.15} & \underline{0.603}\,/\,{\scriptsize 0.606} & \underline{0.367}\,/\,{\scriptsize 0.358} \\
\methodname, 8 refs. & \textbf{18.34} & \textbf{0.650} & \textbf{0.340} \\
\midrule

\multicolumn{4}{l}{\emph{RealEstate10K}$^\dagger$ (64 scenes, 41{,}170 views, $K\in\{6,8,10,12\}$)} \\
3DGS render & 20.23 & 0.786 & 0.266 \\
Difix3D+, 1 ref. & 21.05 & \underline{0.790} & 0.188 \\

SyncFix, 1 / our 8 refs. & \underline{21.17}\,/\,{\scriptsize 20.89} & 0.759\,/\,{\scriptsize 0.757} & \underline{0.184}\,/\,{\scriptsize 0.190} \\
\methodname, 8 refs. & \textbf{23.36} & \textbf{0.836} & \textbf{0.153} \\
\midrule \\
\multicolumn{4}{l}{\emph{nuScenes} (80 scenes, 43{,}422 views)} \\

3DGS render & 15.63 & 0.577 & 0.625 \\
Difix3D+, 1 ref. & 16.24 & 0.514 & 0.428 \\
SyncFix, 1 / our 8 refs. & \underline{17.54}\,/\,{\scriptsize 17.38} & \underline{0.550}\,/\,{\scriptsize 0.551} & \underline{0.400}\,/\,{\scriptsize 0.407} \\
\methodname, 8 refs. & \textbf{19.89} & \textbf{0.618} & \textbf{0.349} \\
\bottomrule
\end{tabular}
}
  \label{tab:supp_zs_full}
\end{table}

\subsection{Data}
\label{sec:supp_zs_data}

\nbf{Frames}
This section describes the zero-shot data of \cref{sec:zeroshot}. All three refiners run at $960{\times}540$, so we first bring every scene to $960{\times}540$ pinhole frames. Every method sees the same images, cameras and 3DGS renders. Mip-NeRF\,360 (all 9 public scenes) is center-cropped to 16:9. NeRFBusters (all 12 scenes) is portrait phone video, so each frame is undistorted, rotated to landscape with its camera, and brought to $960{\times}540$ without upsampling.

\nbf{Training and target views}
On Mip-NeRF\,360, targets are every 8th image. The $K$ training views are drawn from the rest. On NeRFBusters, targets are 30 evenly spaced frames of the separate evaluation video and the training views come from the training video.

\nbf{3D Gaussian splatting}
We use SyncFix's 3DGS fitting recipe for its DL3DV data. It trains for 3000 iterations with sparse Adam from SfM points. Every fit must reach a mean training-view PSNR above 25\,dB.

\nbf{References and scoring}
References come only from the 3DGS training views, and no target frame is in any reference or warp pool.

\subsection{Results}
\label{sec:supp_zs_results}

\nbf{Feed-forward renders (AnySplat)}
\label{sec:supp_zs_anysplat}
SyncFix's paper evaluates Mip-NeRF\,360 on renders of the feed-forward model AnySplat, and we follow their evaluation protocol. For each scene, AnySplat builds the scene from 10 photographs. Every method refines the same renders, with references from these 10 inputs. We report 8 scenes (224 views) and leave out \emph{flowers}, where AnySplat itself fails. \methodname~is best on every metric here (\cref{tab:supp_zs_anysplat}).

\begin{table}[htbp]
  \centering\footnotesize
  \caption{\textbf{Zero-shot on Mip-NeRF\,360 with AnySplat renders} (\cref{sec:supp_zs_anysplat}). The top block follows SyncFix's protocol. The bottom block uses target cameras that are estimated without any target image. Values are ranked within each block.}
  \resizebox{\columnwidth}{!}{\setlength{\tabcolsep}{3pt}
\begin{tabular}{lcccc}
\toprule
Method & PSNR$\uparrow$ & SSIM$\uparrow$ & LPIPS$\downarrow$ & DreamSim$\downarrow$ \\
\midrule
\multicolumn{5}{l}{\textit{Target cameras from VGGT on inputs and targets (SyncFix's protocol)}} \\
AnySplat render (input) & 11.74 & 0.297 & 0.606 & 0.257 \\
Difix3D+, 1 ref. & 12.00 & 0.285 & \underline{0.493} & \underline{0.150} \\
SyncFix, 1 ref./view & \underline{12.34} & \underline{0.290} & 0.532 & 0.151 \\
\methodname, 8 refs. & \textbf{14.76} & \textbf{0.346} & \textbf{0.454} & \textbf{0.119} \\
\midrule
\multicolumn{5}{l}{\textit{Target cameras from the dataset, aligned on the 10 inputs only}} \\
AnySplat render (input) & 11.43 & 0.275 & 0.675 & 0.263 \\
Difix3D+, 1 ref. & 11.54 & 0.255 & \underline{0.582} & \underline{0.165} \\
SyncFix, 1 ref./view & \underline{11.70} & \underline{0.258} & 0.619 & 0.166 \\
\methodname, 8 refs. & \textbf{13.63} & \textbf{0.312} & \textbf{0.557} & \textbf{0.137} \\
\bottomrule
\end{tabular}
}
  \label{tab:supp_zs_anysplat}
\end{table}

\nbf{DTU}
\label{sec:supp_llff_dtu}
DTU (15 scans, 420 views) is in neither GLD's nor DA3's training data, and we use the same protocol (\cref{tab:supp_llff_dtu}). \methodname~fails on DTU (\cref{sec:supp_failures}).

\begin{table}[htbp]
  \centering\footnotesize
  \caption{\textbf{Zero-shot on DTU} (\cref{sec:supp_llff_dtu}), with $K\in\{6,12\}$ and renders after 1k and 3k iterations. DTU is a failure case of \methodname~(\cref{sec:supp_failures}).}
  \resizebox{\columnwidth}{!}{\setlength{\tabcolsep}{3pt}
\begin{tabular}{lcccccc}
\toprule
Method & PSNR$\uparrow$ & SSIM$\uparrow$ & LPIPS$_\text{A}\downarrow$ & LPIPS$_\text{V}\downarrow$ & DSim$\downarrow$ & FID$\downarrow$ \\
\midrule
\multicolumn{7}{l}{\emph{DTU} (15 scenes, 420 views, failure case)} \\
3DGS render & 21.35 & .768 & .343 & .414 & .105 & 117.5 \\
Difix3D+, 1 ref. & 21.15 & .713 & .202 & .318 & .057 & 50.5 \\
SyncFix, 1 ref./view & 20.96 & .679 & .197 & .317 & .051 & 49.7 \\
\methodname, 8 refs. & 14.07 & .408 & .737 & .685 & .521 & 294.3 \\
\bottomrule
\end{tabular}
}
  \label{tab:supp_llff_dtu}
\end{table}

\nbf{Tanks and Temples, Deep Blending and RealEstate10K}
\label{sec:supp_zs_more}
These datasets are in neither GLD's pretraining data nor our fine-tuning data. We use every Tanks and Temples\cite{Knapitsch2017} scene we could register (20), every Deep Blending\cite{deepblending} scene with enough frames (17), and RealEstate10K\cite{re10kZhou2018} test clips posed with COLMAP. Frames, targets, 3DGS, references and scoring are as for Mip-NeRF\,360. The full RealEstate10K set of the main paper is built like the DL3DV test set (64 clips, 41{,}170 target views).

\section{Control Experiments}
\label{sec:supp_controls}

\subsection{SyncFix Given \methodname's Warp}
\label{sec:supp_controls_matched}
\label{sec:supp_a18}
To test how much our warp can help improve our next best published baseline, SyncFix, we give the warp to the released SyncFix checkpoint at inference, without retraining it, in two ways. The warp is either added as a second reference image or used in place of SyncFix's own reference. Neither improves SyncFix over \methodname~(\cref{tab:supp_a18}). 

\begin{table}[htbp]
  \centering\footnotesize
  \caption{\textbf{SyncFix given \methodname's warp}\subsetmark{} at inference, without retraining (\cref{sec:supp_a18}). \subsetnote}
  \resizebox{\columnwidth}{!}{\setlength{\tabcolsep}{3pt}
\begin{tabular}{lccc}
\toprule
Method & PSNR$\uparrow$ & LPIPS$\downarrow$ & DSim$\downarrow$ \\
\midrule
SyncFix, its own reference & 18.00 & \underline{0.294} & \underline{0.116} \\
SyncFix, + \methodname's warp as a reference & \underline{18.03} & 0.299 & 0.118 \\
SyncFix, \methodname's warp instead of its reference & 17.98 & 0.335 & 0.148 \\
\methodname, 4 refs. & \textbf{20.27} & \textbf{0.265} & \textbf{0.094} \\
\bottomrule
\end{tabular}
}
  \label{tab:supp_a18}
\end{table}

\subsection{Consistency across Pass Boundaries}
\label{sec:supp_controls_crosspass}
\label{sec:supp_crosspass}
A pass refines up to five neighboring target views together (\cref{sec:setup}). A scene is refined in many passes, so two neighboring views can fall into different passes. \Cref{tab:main} reports consistency both within a pass and across two passes. \methodname~is as consistent across passes as within a pass, while SyncFix's CVSC drops to the level of the input render. SyncFix makes the views of one pass agree through joint attention, which does not reach views in another pass. \methodname~instead gives neighboring targets nearly the same inputs in any pass. Their nearest training views overlap, and where a training view sees the surface, both warps copy the same pixels through the same depth maps. Since the one-step output depends mainly on these inputs, neighboring outputs agree more across passes.

\section{Additional Ablations and Analyses}
\label{sec:supp_abl}

\label{sec:supp_abl_main}
\label{sec:abl_latent}

\subsection{Warp Construction}
\label{sec:supp_warp_abl}

\nbf{Warp construction steps}
\Cref{tab:supp_warp_ladder} builds the warp of \cref{sec:supp_warp} adding one step at a time, from a z-buffer warp of the four references to our final warp method. Every step but the first improves the warp on the pixels that all rows cover. The largest gains come from the empty-space test (W5), choosing among the views' depth proposals instead of taking the nearest (W3), the learned chooser (W4) and computing depth from full-resolution input image to DA3 (W6). Using all training views first lowers the PSNR (W1), since more views bring more wrong depths. The components added after W1 make the extra views more useful.

\begin{table}[htbp]
  \centering\footnotesize
  \caption{\textbf{Warp construction} on all test views, adding one component per row. Rows W0--W5 use DA3 depth at $280{\times}504$, and W6 and W7 use it at $532{\times}952$. Cov.\ is the fraction of pixels covered. PSNR$_\text{cov}$ is measured on the pixels the row covers, and PSNR$_\text{common}$ on the pixels every row covers. Row G is the forward warp of GEN3C and GenRec.}
  \resizebox{\columnwidth}{!}{\setlength{\tabcolsep}{3pt}
\begin{tabular}{llcccc}
\toprule
 & Warp & Cov. & PSNR$_\text{cov}$ & PSNR$_\text{common}$ & LPIPS \\
\midrule
W0 & z-buffer, 4 references & 0.790 & 16.73 & 16.91 & 0.520 \\
W1 & + all training views & 0.843 & 16.20 & 16.50 & 0.556 \\
W2 & + half-pixel fix & 0.854 & 16.15 & 16.54 & 0.561 \\
W3 & + upper-median depth & 0.868 & 16.76 & 17.04 & 0.515 \\
W4 & + learned chooser & 0.869 & 17.10 & 17.41 & 0.526 \\
W5 & + empty-space test & \textbf{0.894} & 17.64 & 18.12 & 0.512 \\
W6 & + full-resolution depth & 0.890 & \underline{18.00} & \underline{18.45} & \underline{0.501} \\
W7 & + slope visibility, $7{\times}7$ filter (final) & \underline{0.892} & \textbf{18.12} & \textbf{18.60} & \textbf{0.464} \\
\midrule
G & GEN3C/GenRec forward warp & 0.804 & 17.31 & -- & 0.546 \\
\bottomrule
\end{tabular}
}
  \label{tab:supp_warp_ladder}
\end{table}

\nbf{Our warp vs.\ the GenRec warp}
\label{sec:supp_warp_vs_genrec}
We compare our warp with the forward warp of GEN3C~\cite{ren2025gen3c3dinformedworldconsistentvideo} and GenRec~\cite{celen2026genrec}, with the same depth, views and targets (\cref{tab:supp_warp_vs_genrec}). Ours covers more of the image, is more accurate on the pixels both cover, and has a lower LPIPS. Forward warping leaves speckle and holes inside surfaces and blends front and back surfaces into ghosted edges. Refiners trained with each warp are compared in \cref{tab:warpuse_which}. 

\begin{table}[htbp]
  \centering\footnotesize
  \caption{\textbf{Our warp vs.\ the GenRec warp}\subsetmark{} on the test subset, with the same depth, views and targets. The columns are as in \cref{tab:supp_warp_ladder}. PSNR$_\text{frame}$ and LPIPS are measured on the full frame after push-pull filling. \subsetnote}
  \resizebox{\columnwidth}{!}{\setlength{\tabcolsep}{3pt}
\begin{tabular}{lccccc}
\toprule
Warp & Cov.$\uparrow$ & PSNR$_\text{cov}\uparrow$ & PSNR$_\text{common}\uparrow$ & PSNR$_\text{frame}\uparrow$ & LPIPS$\downarrow$ \\
\midrule
GEN3C/GenRec forward warp & 0.807 & 17.19 & 17.48 & 16.38 & 0.549 \\
\methodname~(ours) & \textbf{0.895} & \textbf{18.03} & \textbf{18.52} & \textbf{17.24} & \textbf{0.467} \\
\bottomrule
\end{tabular}
}
  \label{tab:supp_warp_vs_genrec}
\end{table}

\begin{table}[tbp]
  \centering\footnotesize
  \caption{\textbf{Our warp against prior approaches}\subsetmark\textbf{.} The refiners are retrained with warps built using different methods and otherwise match in all other aspects. All are scored on the test subset. \subsetnote}
  \resizebox{\columnwidth}{!}{\setlength{\tabcolsep}{2.5pt}
\begin{tabular}{lllcccc}
\toprule
& Source & Conditioning & PSNR$\uparrow$ & SSIM$\uparrow$ & LPIPS$\downarrow$ & DSim$\downarrow$ \\
\midrule
No warp & render & -- & 18.55 & .612 & .375 & .226 \\
GenRec's warp & render & GenRec warp & \underline{18.90} & \underline{.620} & \underline{.353} & \underline{.205} \\
\methodname's warp & render & our warp & \textbf{19.18} & \textbf{.628} & \textbf{.341} & \textbf{.191} \\
\bottomrule
\end{tabular}
}
  \label{tab:warpuse_which}
\end{table}

\nbf{Warp vs.\ no warp}
The final model and its no-warp counterpart in \cref{tab:ladder} share the same latent, the schedule and the decoder adaptation. The model with the warp has the higher PSNR in all 40 scenes. Where a training view sees the target, it restores what is there (\cref{fig:warps}).

\begin{figure*}[tbp]
  \centering
  \includegraphics[width=\textwidth,height=0.62\textheight,keepaspectratio]{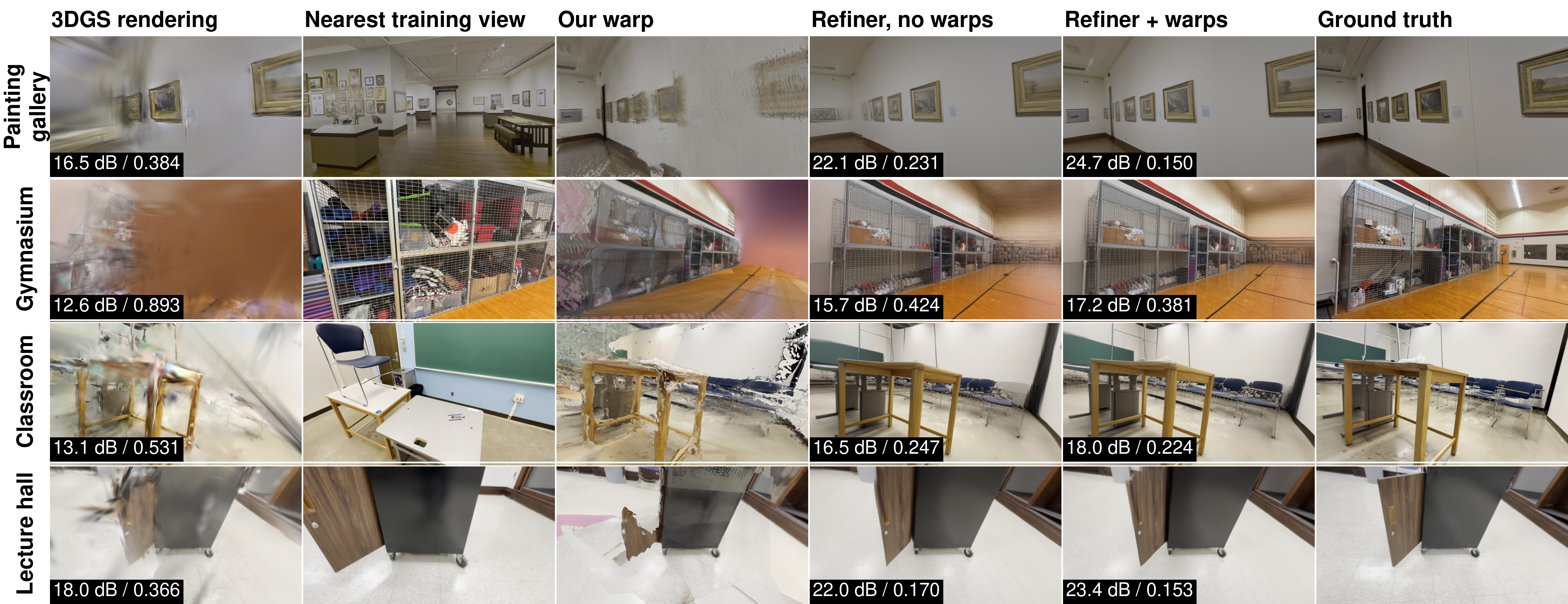}
  \caption{\textbf{Benefit of conditioning on training-view warps} on test views. The labels give PSNR (dB)\,/\,LPIPS, and reddish purple marks pixels that no training view sees.}
  \label{fig:warps}
\end{figure*}

\nbf{Combining the views and the chooser's inputs}
\Cref{tab:supp_chooser} compares the four ways of combining the visible views and retrains the chooser with each input group removed, or with one group only. The learned blend is better than copying the nearest training view or the single best-scored view. It also beats every fixed rule we tried, such as the per-pixel median, the equal-weight mean and Unstructured Lumigraph weights~\cite{Buehler2001ULR}. The table also lists an \emph{oracle}, which at each pixel copies the view whose color is closest to the ground truth. It needs the ground-truth image, so it only serves as an upper bound. Removing any one input group costs little. We keep all of them since each helps slightly and the chooser is a small network.

\begin{table}[htbp]
  \centering\footnotesize
  \caption{\textbf{Combining the views and chooser inputs}\subsetmark\textbf{.} The table gives the PSNR (dB) on covered pixels of the 2{,}287 test-subset views with at least 1{,}000 covered pixels. The bottom block retrains the chooser with one input group removed, or with one group only. Values are ranked within each block, without the oracle. \subsetnote}
  \resizebox{\columnwidth}{!}{\begin{tabular}{lc}
\toprule
Combination & PSNR$\uparrow$ \\
\midrule
Nearest training view & 15.92 \\
Hard choice (chooser argmax) & \underline{16.18} \\
\textbf{Soft blend (ours)} & \textbf{16.97} \\
Oracle (uses the ground truth) & 19.40 \\
\midrule
Chooser inputs (soft blend) & PSNR$\uparrow$ \\
\midrule
All inputs & \textbf{16.97} \\
without pose & \underline{16.95} \\
without depth & 16.92 \\
without resampling & 16.92 \\
without color & 16.89 \\
without visibility & \underline{16.95} \\
pose only & 16.83 \\
color only & 16.59 \\
\bottomrule
\end{tabular}
}
  \label{tab:supp_chooser}
\end{table}

\subsection{Filling the Warp's Holes}
\label{sec:supp_fill}
We try out several methods to fill the uncovered pixels of our warp and pick the best one for our final model (\cref{tab:supp_fill}). LaMa~\cite{suvorov2021resolutionrobustlargemaskinpainting} fills holes better than the non-learned push-pull interpolation. FLUX.1 Fill~\cite{flux2024} is no better than push-pull interpolation and invents content (e.g.\ a person or a painting) where nothing was observed. However, the better fill method advantage does not carry over to the refiner output quality: a refiner trained on LaMa-filled warps scores the same. Thus, we keep push-pull since it has the least cost at inference. The unseen region is completed by the refiner latent bridge model eventually and push-pull interpolation for filling uncovered regions for the warps ensures the warps encoded by depth anything are closer to the DA3 latent space distribution.
\begin{table}[htbp]
  \centering\footnotesize
  \caption{\textbf{Filling the warp's holes} on the 28{,}724 test views with holes. FLUX.1 Fill is run on 49 views of the test subset. \subsetnote}
  \resizebox{\columnwidth}{!}{\setlength{\tabcolsep}{4pt}
\begin{tabular}{lccc}
\toprule
Hole fill & PSNR$_\text{holes}$ & PSNR$_\text{frame}$ & LPIPS \\
\midrule
\multicolumn{4}{l}{\emph{all 28{,}724 test views with holes (15\% of pixels)}} \\
Push-pull (ours) & 14.39 & 16.55 & 0.484 \\
Nearest covered pixel & 14.34 & 16.86 & 0.483 \\
Zeros & 5.12 & 13.31 & 0.505 \\
LaMa & 15.02 & 17.12 & 0.482 \\
\midrule
\multicolumn{4}{l}{\emph{seeded sample of the test subset\subsetmark: 49 views (13\% holes)}} \\
Push-pull (ours) & 13.98 & 15.53 & 0.521 \\
LaMa & 14.39 & 15.97 & 0.519 \\
FLUX.1 Fill & 13.96 & 15.90 & 0.525 \\
FLUX.1 Fill + training view & 13.99 & 16.00 & 0.525 \\
\bottomrule
\end{tabular}
}
  \label{tab:supp_fill}
\end{table}

\subsection{Further Baselines}
\label{sec:supp_more_baselines}
\Cref{tab:supp_more_baselines} reports GeoQuery, a baseline that is not in \cref{tab:main}, on all test views and metrics.

\begin{table}[htbp]
  \centering\footnotesize
  \caption{\textbf{Further baselines} on all views of the DL3DV test set. Refs.\ and $^\star$ are as in \cref{tab:main}, and the SyncFix and \methodname~rows are repeated from it.}
  \resizebox{\columnwidth}{!}{\setlength{\tabcolsep}{3pt}
\begin{tabular}{llccccc}
\toprule
Method & Refs. & PSNR$\uparrow$ & SSIM$\uparrow$ & LPIPS$\downarrow$ & DSim$\downarrow$ & FID$\downarrow$ \\
\midrule
3DGS render (input) & -- & 16.53 & 0.607 & 0.460 & 0.306 & 83.33 \\
\midrule
GeoQuery~\cite{cao2026geoquerygeometryquerydiffusionsparseview} & 1 & 17.09 & 0.612 & 0.365 & 0.173 & 19.38 \\
\midrule
SyncFix (paper ckpt.) & 1/view & 18.02 & 0.581 & 0.294 & 0.117 & 12.09 \\
\methodname\ (final) & 8$^\star$ & \textbf{20.44} & \textbf{0.669} & \textbf{0.261} & \textbf{0.091} & \textbf{9.56} \\
\bottomrule
\end{tabular}
}
  \label{tab:supp_more_baselines}
\end{table}

\subsection{Design Studies}
\label{sec:supp_design}
\Cref{tab:supp_design} collects two more choices. Integrating the bridge in more \emph{sampling steps} lowers every metric. The regression target does not depend on $t$, so the one-step prediction already covers the whole path (\cref{sec:bridge}). As \emph{references}, the training views nearest to each target work better than the single reference that SyncFix's data pairs with each target.

\begin{table}[htbp]
  \centering\footnotesize
  \caption{\textbf{Design studies}\subsetmark{} on the test subset. Values are ranked within each study. \subsetnote}
  \resizebox{\columnwidth}{!}{\setlength{\tabcolsep}{3pt}
\begin{tabular}{llccc}
\toprule
Study & Setting & PSNR$\uparrow$ & LPIPS$\downarrow$ & DSim$\downarrow$ \\
\midrule
Sampling steps & \textbf{1 (ours)} & \textbf{20.27} & \textbf{.265} & \textbf{.094} \\
 & 3 & \underline{19.87} & \underline{.284} & \underline{.096} \\
 & 9 & 19.42 & .304 & .108 \\
 & 17 & 19.22 & .311 & .114 \\
\midrule
References & SyncFix's own reference & \underline{19.95} & \underline{.275} & \underline{.103} \\
 & nearest training views (ours) & \textbf{20.27} & \textbf{.265} & \textbf{.094} \\
\bottomrule
\end{tabular}
}
  \label{tab:supp_design}
\end{table}

\section{Failure Analysis}
\label{sec:supp_failures}

\nbf{Long focal lengths: DTU}
On DTU \cite{Jensen_2014_CVPR}, \methodname's outputs turn into blocky noise (\cref{tab:supp_llff_dtu,fig:supp_zs_dtu_failure}), even though the warp of the same targets covers most of the target. DTU's focal length is about 3.7 times DL3DV's. Halving it in the camera input of the model without warps removes the failure, so the camera conditioning does not handle focal lengths far longer than in training. SyncFix and Difix3D+ do not use the intrinsics, so they are not influenced by this discrepancy in focal length between DL3DV and zero shot datasets with different focal lengths.

\begin{figure}[tbp]
  \centering
  \includegraphics[width=\columnwidth,height=0.62\textheight,keepaspectratio]{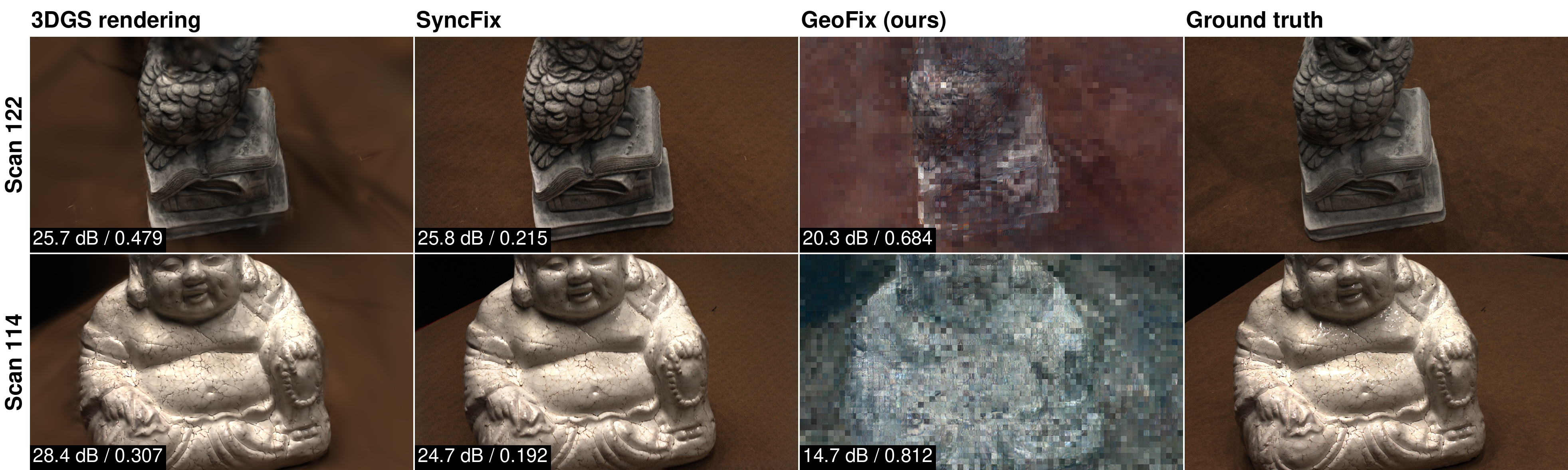}
  \caption{\textbf{Zero-shot failure on DTU} (\cref{sec:supp_llff_dtu}). The labels give PSNR\,/\,LPIPS.}
  \label{fig:supp_zs_dtu_failure}
\end{figure}

\nbf{Zoom augmentation}
\label{sec:supp_zoomaug}
We continue training the final bridge, which was trained for 28k steps, with two changes. First, we also use the \textit{normalized encoding} (\cref{sec:supp_zs_genwildsplat}) during training. It makes the camera term between two views depend on the ratio of their focal lengths instead of their product. Second, \textit{zoom augmentation} crops the center of each view with probability 0.5 by a factor $1/s$ and resizes it back. Here $s$ is log-uniform in $[1,4]$ for references and in $[1,2]$ for the target, and the intrinsics are updated to match. The model therefore sees focal lengths up to 4 times DL3DV's. \Cref{tab:supp_zoomaug} compares the result, after its own pixel stage and decoder adaptation, on the same views. The normalized encoding alone removes most of the failure on DTU and GenWildSplat. Zoom augmentation then gives the best PSNR of all methods on DTU. It leaves NeRFBusters unchanged and costs little on the DL3DV test subset. SyncFix and Difix3D+ keep a lower LPIPS on DTU and GenWildSplat.

\begin{table*}[ht]
  \centering\footnotesize

  \caption{\textbf{Zoom augmentation and the normalized camera encoding} (\cref{sec:supp_zoomaug}). ``+ norm.\ enc.'' uses the final weights with the normalized encoding at inference only. ``+ zoom aug.'' is trained further with both changes. \methodname~uses 4 references on the DL3DV test subset and 8 elsewhere. \subsetnote}
  \setlength{\tabcolsep}{3.5pt}
  \resizebox{\linewidth}{!}{\begin{tabular}{lr|cccccc|cccccc}
    \toprule
    & & \multicolumn{6}{c|}{PSNR$\uparrow$} & \multicolumn{6}{c}{LPIPS$\downarrow$} \\
    Dataset & Views & 3DGS & Difix3D+ & SyncFix & final & + norm.\ enc. & + zoom aug. & 3DGS & Difix3D+ & SyncFix & final & + norm.\ enc. & + zoom aug. \\
    \midrule
    DTU & 420 & 21.35 & \underline{21.15} & 20.96 & 14.07 & 21.12 & \textbf{22.19} & .343 & \underline{.202} & \textbf{.197} & .737 & .259 & .231 \\
    GenWildSplat & 268 & 12.74 & 12.41 & 12.32 & 11.13 & \underline{13.23} & \textbf{13.29} & .630 & \underline{.496} & \textbf{.491} & .710 & .507 & .509 \\
    NeRFBusters & 1{,}440 & 14.49 & 14.63 & 15.52 & 16.64 & \textbf{16.69} & \underline{16.67} & .606 & .503 & .458 & .465 & \underline{.457} & \textbf{.455} \\
    DL3DV test subset\subsetmark & 2{,}306 & 16.51 & 16.75 & 18.00 & \textbf{20.27} & -- & \underline{20.18} & .461 & .340 & .294 & \textbf{.265} & -- & \underline{.266} \\
    \bottomrule
  \end{tabular}} 
  \label{tab:supp_zoomaug}
\end{table*}

\begin{figure*}[tbp]
  \centering
  \includegraphics[width=\suppfigw,height=0.82\textheight,keepaspectratio]{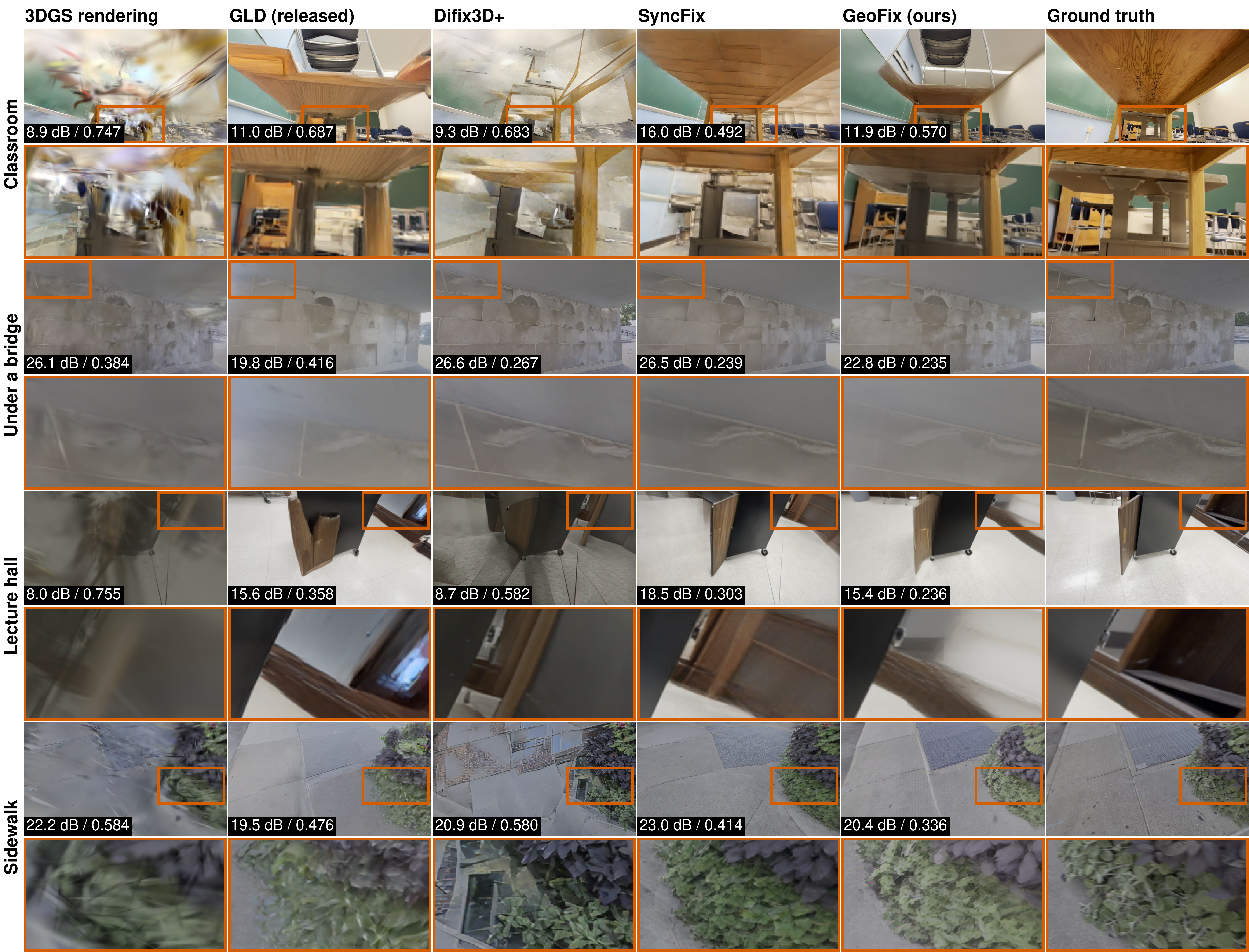}
  \caption{\textbf{Failure cases.} These are the test views where SyncFix beats \methodname~by the most PSNR, one per scene. The boxes are enlarged below each row for the boxed region, and the labels give PSNR\,/\,LPIPS.}
  \label{fig:supp_failures}
\end{figure*}

\begin{figure*}[tbp]
  \centering
  \includegraphics[width=\suppfigw,height=0.82\textheight,keepaspectratio]{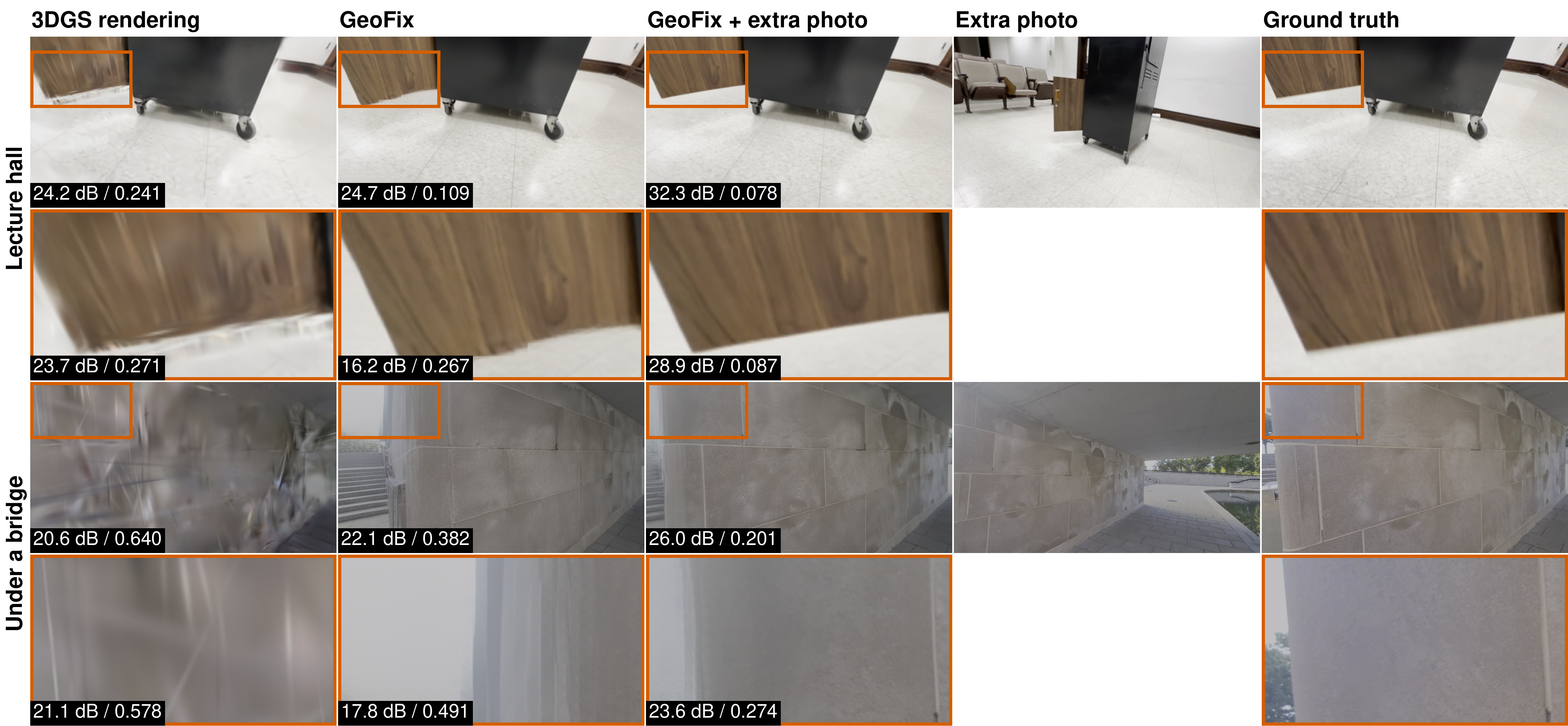}
  \caption{\textbf{Does the failure go away with the right view?} We add one photograph that sees the boxed region as an extra reference and warp source. It is neither a training view nor within 10 frames of the target. The labels give PSNR\,/\,LPIPS of the image and inside the box.}
  \label{fig:supp_failure_probe}
\end{figure*}

\begin{figure*}[tbp]
  \centering

  \includegraphics[width=\suppfigw,height=0.82\textheight,keepaspectratio]{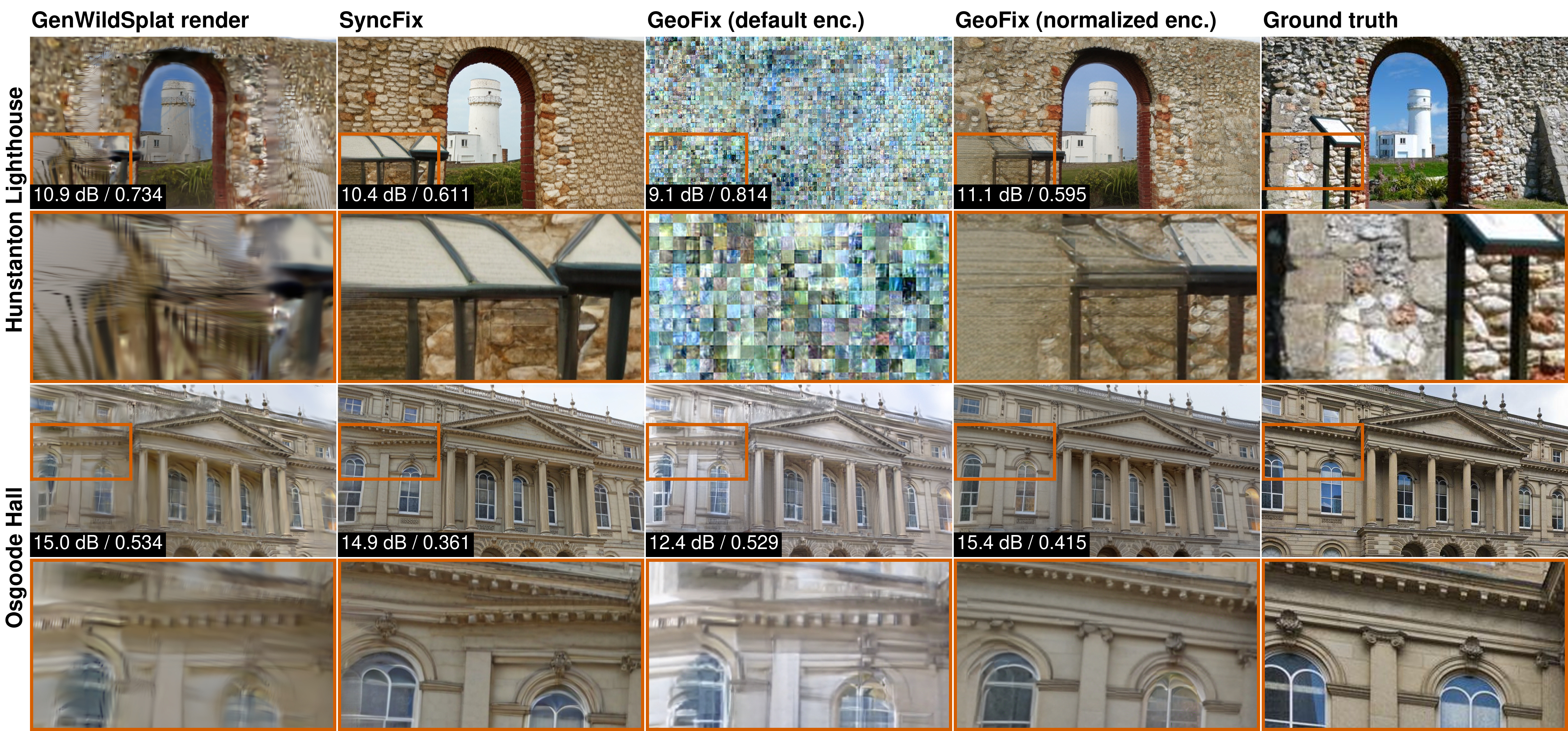}
  
  \caption{\textbf{Default vs.\ normalized camera encoding on GenWildSplat renders} with the same weights (\cref{sec:supp_zs_genwildsplat}). In the top rows, the default encoding collapses into token noise, and the normalized one removes the collapse. In the bottom rows, the default does not collapse, and the normalized one is as good or better. The labels give PSNR\,/\,LPIPS.}
  \label{fig:supp_zs_genwildsplat_norm}
\end{figure*}

\begin{figure}[htbp]
  \centering
  \includegraphics[width=\columnwidth]{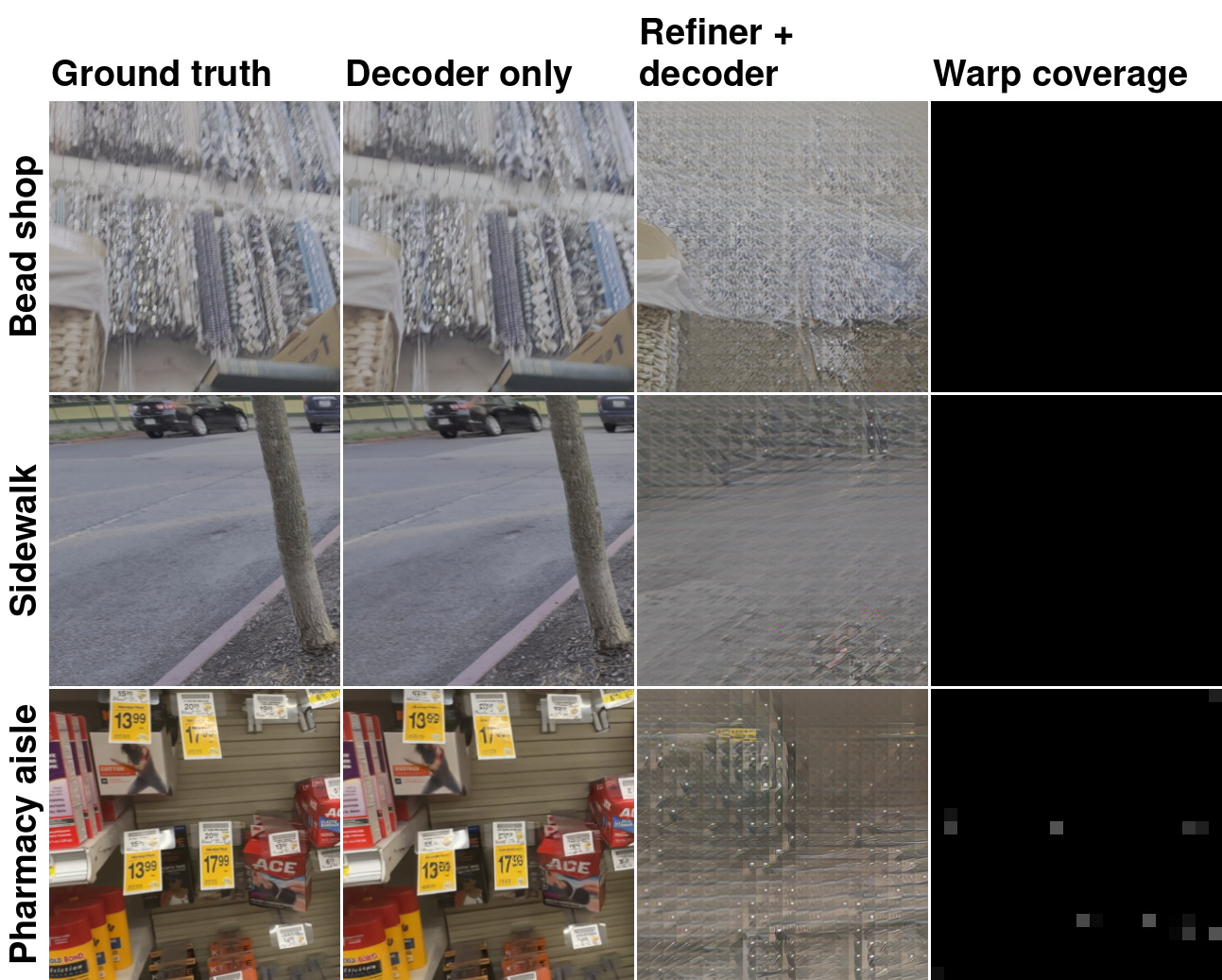}
  \caption{\textbf{Where the texture comes from.} For three test views, we show the $308{\times}308$ pixel crop with the least warp coverage. Decoding the ground truth's latent (second column) gives no waffle texture artifact. Decoding the refined latent (third column) does, where no training view sees the scene (fourth column, white where covered).}
  \label{fig:supp_waffle}
\end{figure}
\nbf{Worst views on the DL3DV test set}
\Cref{fig:supp_failures} shows the test views where SyncFix's PSNR exceeds \methodname's the most, one per scene. In the top row, \methodname~fills the underside of a table with the ceiling seen past its edge. In two rows, its output is sharper than SyncFix's but slightly shifted on a textureless wall and on foliage. In one row, it fills the unseen space behind an open door with the floor. Adding one photograph that sees the failed region, as an extra reference and warp source, removes the failure (\cref{fig:supp_failure_probe}). These failures therefore come from missing or misleading evidence.

\nbf{A token-grid texture}
\label{sec:supp_waffle}
\methodname's outputs show a faint repeating pattern at the 14-pixel token grid (\cref{fig:supp_waffle}), strongest where the training views see little of the scene. The pattern comes from the refined latent and not from the decoder, since decoding the ground truth's latent with the same decoder shows no pattern. We hypothesize that where no training view sees the target, the refined latent is smooth, like an average of plausible latents, and the decoder turns these smooth tokens into the repeating pattern. We leave addressing this failure case as a viable avenue for future work.

\subsection{Renders with Per-View Focal Lengths (GenWildSplat)}

\nbf{GenWildSplat renders of in-the-wild scenes}
\label{sec:supp_zs_genwildsplat}
GenWildSplat~\cite{gupta2026generalizablesparseview3dreconstruction} builds a scene from six unposed photographs and renders each target with that target's lighting and colors. We use 16 MegaScenes~\cite{tung2024megascenesscenelevelviewsynthesis} scenes. Each scene has six inputs, and every other photograph is a target (268 views). We follow GenWildSplat's own evaluation and score on the central 16:9 band at $960{\times}540$ resolution. References come from the six inputs: the nearest one for SyncFix and Difix3D+, and all six for \methodname. MegaScenes is in neither GLD's pretraining nor our fine-tuning data.

With its default camera encoding, \methodname~ catastrophically fails here (\cref{tab:supp_zs_genwildsplat,fig:supp_zs_genwildsplat_norm}). The camera encoding we inherit from GLD multiplies by $K$ where the original formulation of PRoPE~\cite{li2025cameras} uses $K^{-1}$. The term between two views therefore grows with the product of their focal lengths. DL3DV views share one focal length per scene, but these photographs range from 445 to 6{,}594\,px at a width of 960. To address this issue from varying focal lengths in a single pass, we change the camera term on the key/value side from $K_j$ to $K_j^{-1}K_0^2$, with $K_0$ the median DL3DV intrinsics. The term then depends on the ratio of focal lengths instead of their product, and it equals the original term for DL3DV-like cameras ($K_j=K_0$). With the same weights, this normalized encoding removes every failure and is ahead of SyncFix and the render in all 16 scenes. It hurts the performance on the DL3DV test set by only $-0.01$\,dB.

\begin{table}[htbp]
  \centering\footnotesize
  \caption{\textbf{Zero-shot on GenWildSplat renders} (\cref{sec:supp_zs_genwildsplat}). $^\ast$Only 6 inputs exist. $^\S$The normalized camera encoding is used at inference only. $^\ddagger$This diagnostic, not our method, uses the plain reference inverse at inference. An output counts as broken when its DreamSim is above 0.5 and more than 0.2 above the render's. The last block was chosen after seeing the failures, and FID is computed over all views only. Values are ranked within each block, without the input render and the diagnostic.}
  \resizebox{\columnwidth}{!}{\setlength{\tabcolsep}{3pt}
\begin{tabular}{lcccccc}
\toprule
Method & PSNR$\uparrow$ & SSIM$\uparrow$ & LPIPS$\downarrow$ & DreamSim$\downarrow$ & FID$\downarrow$ & Broken \\
\midrule
\multicolumn{7}{l}{\textit{All 268 target views}} \\
GenWildSplat render (input) & 12.74 & 0.409 & 0.630 & 0.303 & 94.4 & -- \\
Difix3D+, 1 ref. & \underline{12.41} & 0.354 & \underline{0.496} & \underline{0.206} & \textbf{52.4} & 0 \\
SyncFix, 1 ref./view & 12.32 & \underline{0.358} & \textbf{0.491} & \textbf{0.202} & 53.8 & 0 \\
\methodname, default camera encoding$^\ast$ & 11.13 & 0.262 & 0.710 & 0.541 & 179.2 & 124 \\
Diagnostic: \methodname, reference $K^{-1}$$^\ddagger$ & 13.16 & 0.388 & 0.526 & 0.235 & 58.6 & 6 \\
\methodname, normalized camera encoding$^\S$ & \textbf{13.23} & \textbf{0.391} & 0.507 & 0.209 & \underline{53.6} & 0 \\
\midrule
\multicolumn{7}{l}{\textit{217 targets seen by the context (${\geq}100$ shared SfM points)}} \\
GenWildSplat render (input) & 13.01 & 0.404 & 0.626 & 0.286 & -- & -- \\
Difix3D+, 1 ref. & \underline{12.65} & 0.349 & \underline{0.483} & \underline{0.192} & -- & 0 \\
SyncFix, 1 ref./view & 12.45 & \underline{0.352} & \textbf{0.479} & \textbf{0.191} & -- & 0 \\
\methodname, default camera encoding$^\ast$ & 11.35 & 0.268 & 0.698 & 0.526 & -- & 97 \\
Diagnostic: \methodname, reference $K^{-1}$$^\ddagger$ & 13.29 & 0.383 & 0.516 & 0.222 & -- & 6 \\
\methodname, normalized camera encoding$^\S$ & \textbf{13.33} & \textbf{0.385} & 0.498 & 0.198 & -- & 0 \\
\midrule
\multicolumn{7}{l}{\textit{52 targets with focal product ${<}2$ (chosen after the fact)}} \\
GenWildSplat render (input) & 12.74 & 0.375 & 0.614 & 0.259 & -- & -- \\
Difix3D+, 1 ref. & 12.53 & 0.326 & \textbf{0.486} & \textbf{0.190} & -- & 0 \\
SyncFix, 1 ref./view & 12.37 & 0.321 & \underline{0.488} & 0.199 & -- & 0 \\
\methodname, default camera encoding$^\ast$ & \underline{12.72} & \underline{0.349} & 0.529 & 0.227 & -- & 0 \\
Diagnostic: \methodname, reference $K^{-1}$$^\ddagger$ & 13.21 & 0.369 & 0.502 & 0.199 & -- & 0 \\
\methodname, normalized camera encoding$^\S$ & \textbf{13.12} & \textbf{0.363} & 0.498 & \underline{0.198} & -- & 0 \\
\bottomrule
\end{tabular}
}
  \label{tab:supp_zs_genwildsplat}
\end{table}

\section{Data Use and Societal Impact}
\label{sec:supp_ethics}
\nbf{Data}
All datasets in this paper are public and are used under their licenses: DL3DV, Mip-NeRF\,360, NeRFBusters, Tanks and Temples, Deep Blending, RealEstate10K, nuScenes, DTU and the web photographs of GenWildSplat. Some of them show people, faces or license plates as captured by their creators. We collected no new data and no data from human subjects, so no review by an institutional review board was required. We do not identify, track or analyze any person.

\nbf{Societal impact}
\methodname{} repairs renders of scenes reconstructed from a few photographs. This can make 3D capture cheaper for applications such as virtual tours, cultural-heritage documentation and simulation for robotics and driving. Its main risk is that, where no training view saw the target's content, it fills the image with plausible but invented content that a viewer may take for a capture. This matters most where images serve as evidence or feed safety-critical systems, for example driving simulation. Our warp's reliability maps mark which pixels were observed by some training view, and we report quality separately on observed and unobserved pixels (\cref{sec:setup}). Downstream applications should show this distinction and should not present refined views as captured. Like any reconstruction method, \methodname{} could also be used to reconstruct private spaces from photographs taken without consent. It adds no capability to recognize or identify people, and it only uses views that were already captured.

\suppRefList

\fi

\end{document}